\documentclass[10pt, a4paper,oneside,reqno,titlepage=false]{amsart}

\usepackage[
letterpaper,
top=1in,
bottom=1in,
left=1in,
right=1in]{geometry}

\usepackage[utf8]{inputenc}

\usepackage{amsthm, amsmath, amssymb}
\usepackage{mathtools}
\usepackage{physics}
\usepackage[dvipsnames]{xcolor}
\usepackage{dsfont}
\usepackage{enumitem}
\usepackage[normalem]{ulem}
\usepackage{faktor}
\usepackage{bbm}

\usepackage{etoolbox}
\makeatletter
\patchcmd{\@startsection}{\@m}{\@M}{}{}
\makeatother

\usepackage[colorlinks=true,urlcolor=blue,linkcolor=blue,citecolor=blue, pagebackref,hypertexnames=false]{hyperref}
\usepackage{cleveref}
\usepackage[alphabetic,initials,nobysame]{amsrefs}
\makeatletter
\renewcommand{\print@backrefs}[1]{%
  \space\SentenceSpace\csname br@#1\endcsname
}
\makeatother

\crefname{equation}{}{}

\usepackage{graphicx}

\usepackage{thmtools}
\usepackage{thm-restate}
\newtheorem{theorem}{Theorem}[section]
\newtheorem{corollary}[theorem]{Corollary}
\newtheorem{lemma}[theorem]{Lemma}

\newtheorem{proposition}[theorem]{Proposition}

\theoremstyle{definition}

\newtheorem{remark}[theorem]{Remark}

\renewcommand{\epsilon}{\varepsilon}

\newcommand{\R}{\mathbb{R}}
\newcommand{\N}{\mathbb{N}}

\newcommand{\Z}{\mathbb{Z}}

\newcommand{\mP}{\mathcal{P}}
\newcommand{\mG}{\mathcal{G}}

\newcommand{\mM}{\mathcal{M}}

\newcommand{\mC}{\mathcal{C}}

\newcommand{\x}{\mathbf{x}}
\newcommand{\y}{\mathbf{y}}

\newcommand{\lean}{\textbf{\textcolor{OliveGreen}{Lean}}}

\newcommand{\mT}{\mathcal{T}}
\newcommand{\mR}{\mathcal{R}}

\newcommand{\trig}{\mathcal{G}}

\newcommand{\BW}[1]{\|{#1}\|_{\rm BW}}
\newcommand{\sos}{\mathrm{sos}}
\newcommand{\err}{\mathrm{err}}
\newcommand{\GOE}{\mathrm{GOE}}
\newcommand{\expec}{\mathbb{E}}

\newcommand{\Hess}{\nabla^2_{\hspace{-0.05cm} S^n}}
\newcommand{\spgrad}{\nabla_{\hspace{-0.05cm}S^n}}

\newcommand{\normal}{\mathcal{N}(0, 1)}
\newcommand{\Id}{\mathrm{Id}}

\newcommand{\bu}{\mathbf{u}}

\newcommand{\con}[1]{\mC_{#1}^{\rm loc}}

\newcommand{\conglb}[1]{\mC_{#1}^{\rm gbl}}
\newcommand{\conBR}[1]{\mC_{#1}^{\rm BR}}

\newcommand{\e}{\varepsilon}

\DeclareMathOperator{\vol}{vol}

\DeclareMathOperator{\dist}{dist}
\DeclareMathOperator{\prob}{\mathbb{P}}
\DeclareMathOperator{\sosdeg}{sosdeg}
\newcommand{\pos}{\mathcal{P}}

\newcommand{\CL}{\mathrm{CL}}

\title[Average-case bounds for sum-of-squares representations]{Positive polynomials on the sphere:\\ average-case degree bounds for sum-of-squares representations}

\author{Lorenzo Baldi}
\address{Goethe-Universit{\"a}t Frankfurt, Frankfurt am Main, Germany}
\email{baldi@math.uni-frankfurt.de}
\author{Khazhgali Kozhasov}
\address{Universit\'e C\^ote d'Azur, Nice, France}
\email{khazhgali.kozhasov@univ-cotedazur.fr}
\author{Lucas Slot}
\address{University of Amsterdam, Amsterdam, Netherlands}
\email{l.f.h.slot@uva.nl}

\thanks{
Lucas Slot has (limited) free access to OpenAI's frontier commercial models through their ``Academic Researchers'' program. 
Lucas Slot is supported by the project ``Foundations of sum-of-squares algorithms: worst-case and beyond'' with file number VI.Veni.242.234 of the research programme Veni ENW which is (partly) financed by the Dutch Research Council (NWO) under the grant \url{https://doi.org/10.61686/GIEOW65108}.  Lorenzo Baldi is funded by the
Deutsche Forschungsgemeinschaft (DFG, German Research Foundation) – Project
number 582983756.       
    }
\date{December 2026}

\begin{document}

\begin{abstract}
    We propose a new probabilistic approach for studying sum-of-squares (SOS) representations of positive polynomials on the unit sphere. We combine techniques from random real algebraic geometry with existing degree bounds for SOS representations in the worst-case and generic regimes to obtain the first asymptotic results on the average-case complexity of SOS representations under a fixed-dimensional Gaussian model. The applied counterpart of our results is an average-case analysis of the convergence rate of the SOS hierarchy for polynomial optimization on the sphere. In particular, we prove that for any $\alpha < 14/3 \approx 4.67$, the \emph{expected} error of the hierarchy at level $k \in \N$ is at most $O(1/k^{\alpha})$, while its \emph{worst-case} error is known to be in~$\Theta(1/k^4)$ for normalized forms. Furthermore, we show that the expected error of the hierarchy is at least $\Omega(1/k^{284})$, ruling out superpolynomial convergence in $k$ on average. Our results apply for all centered non-degenerate Gaussian distributions on the space of homogeneous polynomials, and also generalize to the setting of smoothed analysis, which interpolates between the average and the worst case.
\end{abstract}

\maketitle

\subsection*{AI disclosure}
While the idea for the research direction in this document is fully due to the authors, as well as some basic proof strategies (reducing from a global to a local condition number, integrating over the space of polynomials the generic almost-exponential upper bound for the error, proving an anti-concentration inequality for the worst-case instances), the technical work has been conducted with extensive use of GPT 6.2 Astra (and earlier models). The same tools have been used to produce \texttt{Lean} certificates for some intermediate technical results (\Cref{SEC:existingbounds}), as well as an optimized version of the main results of this paper, whose proof is not included here (\Cref{thm:sos_error_expo32}). 
Results with a \texttt{Lean} certificate are marked with \lean{} in the text. The repository can be viewed at \url{https://github.com/Lucas-Slot/AverageCaseConvergenceRates}. Final proofreading of the article has been conducted using GPT Astra 6.3 and Claude Opus 5.5.

The authors substantially elaborated, simplified, and rewrote all the arguments suggested by AI, so that researchers in the community can (hopefully) easily read and refer to this manuscript to understand the results and their proofs. For the sake of clarity and brevity we have chosen to present suboptimal results for the asymptotic estimates. Our main focus is explaining how known results (with as little additional technical machinery as possible) can be combined to improve the existing worst-case bounds to average-case bounds which are quantitatively better.  

\section{Introduction}
A central theme in real algebraic geometry is the study of positive and nonnegative polynomials, as seen for example in Hilbert's 17th problem and its solution by Artin. In particular, the relationship between positive polynomials and \emph{sums of squares}
has been investigated extensively: nowadays, there are many \emph{Positivstellens\"atze} (see for instance the recent textbook \cite{Scheiderer2024}) that answer the question of how to find denominator-free representations of positive polynomials using sums of squares. Modern interest in the subject, and especially in its complexity aspects, has emerged due to the many applications in optimization \cite{Laurent2008, Lasserre2009, theobaldRealAlgebraicGeometry2024}, pioneered by Parrilo and Lasserre \cite{parrilo2000thesis,lasserre2001global}, theoretical computer science~\cite{BarakSteurer2014, KothariPitassi2019, ParriloThomas2019} and quantum information~\cite{Mironowicz2024, APSsurvey}.

One of the drawbacks of denominator-free representations of positive polynomials using sums of squares is that one cannot in general bound the degree of the representations solely in terms of discrete invariants, such as the degree of the polynomial and its number of variables, see, e.g., \cite{Reznick2005} and \cite[Sec.~6.6]{Scheiderer2024} 
Instead, it is necessary to consider \emph{continuous} invariants, which typically measure how close the positive polynomial is to having a zero. There is a substantial literature proving asymptotic degree bounds in terms of such invariants, both in the \emph{worst-case} setting (where one makes no additional assumptions on the positive polynomial to be represented)~\cite{LaurentSlot2026, blomenhofer2026moment}, and in the \emph{generic} setting (where one assumes the positive polynomial satisfies some generic second-order sufficiency condition)~\cite{Nie2014, BachRudi2023}. Typically, one can show much stronger bounds under such a genericity assumption.

In this work, we propose to study this problem for the first time using a \emph{randomized} approach: given a \emph{random} positive polynomial, what can we say about the \emph{average} degree needed to represent it as a sum of squares? On the applied side, this leads naturally to the first average-case analysis of the sum-of-squares hierarchy in polynomial optimization, for fixed number of variables and degree of the objective function, when the order of the hierarchy grows to infinity. Our main results are \Cref{thm:sos_error,thm:sosdeg} below.

To pursue this program, we borrow techniques used in random algebraic geometry to study random real algebraic sets, see e.g. \cite{ShubSmale1993II, EdelmanKostlan1995, Kostlan2002,gayetExponentialRarefactionReal2011,diattaLowDegreeApproximationRandom2022, anconaExponentialRarefactionMaximal2022, lerarioMaximalTypicalTopology2024}, and combine them with existing degree bounds in the worst-case and generic setting. As a first step of this program, we focus in this manuscript on homogeneous polynomials that are strictly positive on the sphere. This setting already captures classical NP-hard optimization problems (e.g., computing the stability number of a graph~\cite{DeKlerk2008}, or the $2 \to 4$ norm of a matrix~\cite{BarakSteurer2012}), can be reformulated as an optimization problem for symmetric tensors \cite{Breiding2019}, and has natural connections to quantum information theory~\cite{fang2021sum,blomenhofer2026moment}. It is also the most fundamental case studied in random real algebraic geometry, see e.g. \cite{fyodorovNumberConnectedComponents2015,diattaLowDegreeApproximationRandom2022}.

\subsection{Positive polynomials, sums of squares, and optimization on the sphere}
\label{sec:notations}
We introduce the notation and concepts needed to state our main results. Let $n \in \N = \{0,1,\dots \}$, and let $\R[\x] = \R[x_0, \ldots, x_n]$ be the ring of $(n+1)$-variate polynomials with real coefficients. We denote by $\R[\vb x]_{\le d}$ the vector space of (non-homogeneous) polynomials of degree $\le d$, and by $\mR_{n, d} \coloneqq \R[\vb x]_{d}$ the space of homogeneous polynomials (or \emph{forms}) of degree $d$. Denote also by
\[
\pos_{n,2d} \coloneqq \{ \, F \in \mR_{n,2d} \mid {F}(\x) > 0 \text{ for all } \x \in S^n \, \}
\]
the convex cone of (strictly) positive forms on the unit sphere $S^{n} \subseteq\R^{n+1}$, and by
\[
    \Sigma_{\le k} \coloneqq \{ \, f_1^2 + \dots + f_m^2 \in \R[\vb x]_{\le k} \mid m \in \N, \ f_i \in \R[\vb x]_{\le \lfloor k/2 \rfloor} \,\}
\]
the convex cone of sum-of-squares polynomials in $\R[\vb x]_{\le k}$. The sums of squares of forms is denoted by $\Sigma_{2d} \subset \mR_{n,2d}$. Finally, for $k \in \N$, the \emph{truncated preordering} of the sphere is denoted by 
\begin{equation}
    \label{EQ:preord}
    \mT_{\le k} \coloneqq \Sigma_{\le k} + \R[\vb x]_{\le k-2} \cdot (1-\norm{\vb x}_2^2) \subseteq \R[\vb x]_{\le k},
\end{equation}
where 
$\norm{\vb x}_2^2 \coloneqq x_0^2 + \dots + x_n^2$. Equivalently,
\begin{equation} \label{EQ:preord_equiv}
    \mT_{\le k} = \{ f \in \R[\x]_{\leq k} : \exists \,\sigma \in \Sigma_{\leq k} 
    \, \text{ s.t. } f(\x) = \sigma(\x) \quad \forall \x \in S^n \}.
\end{equation}

Note that polynomials in $\mT_{\le k}$ are nonnegative on $S^n$.
Schm{\"u}dgen's theorem \cite{Schmudgen1991}, in the case of forms positive on $S^n$, can be stated as follows:
\begin{equation}
    \label{schmudgen}
    \pos_{n,2d} \subseteq \bigcup_{k \in \N} \mT_{\le k} \cap \mR_{n,2d}.
\end{equation}
For $F \in \mR_{n,2d}$, let $F_{\min}$ denote the minimum of $F$ on $S^{n}$. Notice that 
\[
    F_{\min} = \sup \{ \, \lambda \in \R \mid F - \lambda \ge 0 \text{ on } S^{n} \, \} = \sup \{ \, \lambda \in \R \mid F - \lambda \norm{\vb x}_2^{2d} \in \overline{\pos_{n,2d}} \, \},
\]
where the Euclidean closure $\overline{\pos_{n,2d}} \subseteq \mR_{n,2d}$ consists of forms nonnegative on $S^n$. By definition, polynomials in the truncated preordering~\eqref{EQ:preord} are nonnegative on $S^n$, and thus we have $\mT_{\le k} \cap \mR_{n,2d} \subseteq\overline{\pos_{n,2d}}$ for every $k \in \N$.  To avoid trivialities, we assume in the following that $k \ge d$. Then, if we define\footnote{For the equivalence of the two formulations, see e.g. \cite[Lem.~5.4]{blomenhofer2026moment}.}
\begin{align*}
    \sos_k(F) \coloneqq & \sup \{ \, \lambda \in \R \mid F - \lambda \norm{\vb x}_2^{2d} \in \mT_{\le 2k} \, \} \\
    =& \sup \{ \, \lambda \in \R \mid \norm{\x}_2^{2k-2d}\cdot(F - \lambda \norm{\vb x}_2^{2d}) \in \Sigma_{2k} \, \}
\end{align*}
we have $\sos_k(F) \le \sos_{k+1}(F) \le F_{\min}$ for every $k$. Schm{\"u}dgen's theorem \eqref{schmudgen} implies the asymptotic convergence $\sos_{k}(F) \to F_{\min}$ as $k \to \infty$. The sequence $(\sos_k(F))_{k \ge d}$ is called the \emph{sum-of-squares (SOS) hierarchy}. The specific version we consider here (for optimization over $S^n$) is also known as \emph{Reznick's hierarchy}~\cite{reznick1995uniform}.
In its general form, the SOS hierarchy provides a sequence of lower bounds on the minimum of a polynomial over a (compact) semialgebraic set~\cite{lasserre2001global}. 
The value of each fixed level can be computed by solving a semidefinite program, see e.g., \cite{Laurent2008,theobaldRealAlgebraicGeometry2024}. Moreover, the supremum in the definition of $\sos_k$ is attained, since the cone $\mT_{\le 2k}$ is closed and since $\sos_k(F) > - \infty$ (these facts follow, e.g., from \cite[Lem.~6.6.18]{Scheiderer2024} and \eqref{eq:finite_sos}).

We also remark that the even-degree case described above is not restrictive: the optimization of any odd-degree form on $S^n$ can be reduced to the optimization of an even-degree form on $S^{n+1}$ (see e.g. \cite[Lem.~B.2]{doherty2012convergence}). 
For simplicity, we restrict our presentation to even-degree forms, as it is common in the related literature (see e.g. \cite{doherty2012convergence,fang2021sum,blomenhofer2026moment}).

\subsection{Main results: average-case study of the SOS hierarchy}
The SOS hierarchy is one of the main objects of study in polynomial optimization. 
Of particular interest is the behavior as $k \to \infty$ of the error
\[
    \err_{k}(F) \coloneqq F_{\min} - \sos_k(F),
\]
which measures how close the $k$-th level of the hierarchy is to the true global minimum $F_{\min}$. Fixing $n, d \in \N$, a recent result~\cite{blomenhofer2026optimaldegreeboundssumofsquares} shows that 
$\err_k(F) = O(1/k^4)$ in the worst case, and a matching lower bound is also presented.
On the other hand, it is known that~${\err_k(F) = O(k^{-\infty})}$ under a generic second-order condition~\cite{BachRudi2023}\footnote{The notation $\err_k(F) = O(k^{-\infty})$ means that $\err_k(F) \to 0$ faster than any polynomial in $1/k$. We remark that~\cite{BachRudi2023} deals with SOS representations of trigonometric polynomials. As we explain in~\Cref{SEC:BRTransfer}, their result carries over to our setting.}. The central question we wish to address in this paper is which of these two behaviors should be thought of as typical for the SOS hierarchy. To do so, we consider a \emph{random} polynomial $F \in \mR_{n,2d}$ with respect to a Gaussian distribution (always assumed to be non-degenerate centered, unless otherwise specified), as defined precisely in \Cref{sec:background}, and bound its \emph{expected} error $\expec[{\err_k(F)}]$. The Gaussian distribution depends on the choice of an inner product, and we denote its corresponding norm by $\norm{\, \cdot \,}$.

Our main result is that~$\expec[{\err_k(F)}]$ interpolates between the worst-case and generic behavior.

\begin{theorem}
    \label{thm:sos_error}
    Denote by $\prob$ a Gaussian probability measure on $\mR_{n,2d}$, with $n \ge 4$ and $d \ge 2$,
    and let $\expec$ be the corresponding expectation. There exist $4.66 \le \ell_1 \le \ell_2 \le 284$ independent of $n, d$ and~$\prob$, and $k_0 \in \N$, $C_1$, $C_2 >0$ depending on $n, d$ and $\prob$, such that
    \[
        \frac{C_2}{k^{\ell_2}} \le \expec \big[ \, \err_k(F) \, \big] \le \frac{C_1}{k^{\ell_1}}
    \]
    for all $k \geq k_0$.
\end{theorem}
The first inequality above tells us that the expected error of the $k$-th level of the hierarchy does not decrease superpolynomially fast as $k \to \infty$. The second inequality shows that the expected error is smaller than the worst-case error by at least a polynomial factor in $1/k$. We also remark that, combining \Cref{thm:sos_error} with \Cref{prop:smoothed}, we can obtain upper and lower bounds also for $\expec [ \err_k(\tilde{F} + \eta F)]$, where $\tilde{F} \in \mR_{n,2d}$ is fixed, $\eta>0$, and $F$ is a random Gaussian form. This gives a
\emph{smoothed analysis} for the SOS hierarchy, which may provide a more realistic model for the practical complexity of algorithms compared to the average-case and worst-case ones. We refer to \Cref{sec:smoothed} for more details.

The upper bound of~\Cref{thm:sos_error} is a consequence of the following theorem, which is our primary technical contribution. It tells us that $\err_k(F) = O(k^{-\infty})$ as $k \to \infty$ with probability at least $1 - \mathrm{poly}(1/k)$, in the sense that, for every $M>0$, $\err_k$ is $O(\norm{F}/k^M)$ outsite of a set with probability $O(k^{-2/3+\epsilon})$.
\begin{theorem}
\label{THM:sos_error_prob_upper}
Denote by $\prob$ a Gaussian probability measure on $\mR_{n,2d}$, with $n \ge 3$ and $d \ge 2$. For every $M, \e > 0$, there are constants $k_0 \in \N$ depending on $M, \e, n, d$, and $C,c >0$ depending on $M, \e, n, d$ and $\prob$, such that
\[
    \prob\left(\err_k(F) \leq \frac{C \|F\|}{k^M}\right) \geq 1 - \frac{c}{k^{2/3 - \e}}
\]
for all $k \geq k_0$.
\end{theorem}
\Cref{THM:sos_error_prob_upper} allows us to `upgrade' any worst-case error bound of the form $\err_k(F) = O(1/k^\alpha)$, $\alpha > 0$ by taking the expectation. Indeed, applying~\Cref{THM:sos_error_prob_upper} (for sufficiently large $M$) yields
\[
    \expec \big[ \, \err_k(F) \, \big] \lesssim \frac{1}{k^M} + \frac{1}{k^{2/3 - \e}} \cdot \frac{1}{k^\alpha} \lesssim \frac{1}{k^{\alpha + (2/3 - \e)}}.
\]
We will use this strategy in \Cref{sec:proof_expec_sos_error} with $\alpha = 4$ to prove the upper bound of~\Cref{thm:sos_error} from \Cref{THM:sos_error_prob_upper}.
Similarly, in the same section we prove the lower bound of~\Cref{thm:sos_error} from the following probabilistic result.
\begin{theorem}
\label{THM:sos_error_prob_lower}
    Let $n, d \in \N$, $n \ge 4$ and $d \ge 2$, and denote by $\prob$ a Gaussian probability measure on $\mR_{n,2d}$. Then, there exist $k_0 \in \N$ depending on $n$ and $d$, and $C_0>0$ depending on $n,d$ and $\prob$, such that
    for every $0 < C \le C_0$ we can find $c = c(C,n,d, \prob) > 0$ with
\[
\prob\left(\err_k(F) \geq \frac{C\norm{F}}{k^4}\right) \geq \frac{c}{k^{4\cdot \mathrm{dim}(\mR_{4,4})}}
\]
for all $k \geq k_0$.
\end{theorem}
We explain why the exponents $4$ and $\mathrm{dim}(\mR_{4,4}) = 70$ appear in the theorem. There exists a polynomial $F_{\mathrm{hard}}$ in $\mR_{4,4}$ (derived from the Choi-Lam form, see \Cref{THM:worstcaselowerbound}) such that $\err_k(F_{\rm hard}) = \Omega(1/k^4)$. Using this polynomial, for each $n$ and $d$ we construct a family of forms of codimension $70$ in $\mR_{n,2d}$ that satisfy the same error bound. The bound in the theorem comes from estimating the volume of a tubular neighborhood of this family.

\subsection{Main results: average-case SOS representations} We now discuss the consequences of the previous probabilistic results for the complexity of the representation of positive forms using sums of squares. We consider the function
\begin{align*}
    \sosdeg_{2d} \colon \mR_{n,2d} & \longrightarrow \N \cup \{ \infty \} \\
    F & \longmapsto \min \{ \, k \in \N \colon F \in \mT_{\le k} \, \}
\end{align*}
where the minimum of the empty set is defined to be infinity. Schm{\"u}dgen's theorem \eqref{schmudgen} tells us that $\sosdeg_{2d}(F) \in \N$ is finite for all $F \in \pos_{n,2d}$. 

As in the previous section, we interpret $F \in \mR_{n,2d}$ as a random variable with respect to a Gaussian distribution, and perform a probabilistic study of $\sosdeg_{2d}(F)$. 
\begin{theorem}
\label{thm:sosdeg}
    Denote by $\prob$ a Gaussian probability measure on $\mR_{n,2d}$, with $n \ge 4$ and $d \ge 2$. Then there exists a positive real number $4.66\le \ell \le 284$ independent of $d$, $n$ and $\prob$, 
    such that the $m$-th moment of the random variable $\sosdeg_{2d}(F) \mid F \in \pos_{n,2d}$ is finite if $0< m <\ell$, i.e.
    \[
        \expec \big[ \, \sosdeg_{2d}(F)^m \mid F \in \pos_{n,2d} \, \big] < \infty
    \]
    for all $0<m <\ell$.
\end{theorem}
To the best of our knowledge, even finiteness of the first moment has not previously been established explicitly. As in the previous section, the moment bound in \Cref{thm:sosdeg} can be deduced from the following probabilistic statement.

\begin{theorem}
\label{thm:sosdeg_prob}
    Denote by $\prob$ a Gaussian probability measure on $\mR_{n,2d}$, with $n \ge 4$ and $d \ge 2$. Then there exists a positive real number $4.66\le \ell \le 284$ independent of $d$, $n$ and $\prob$, and $k_0 \in \N$, $C >0$ depending on $n$, $d$, and $\prob$, such that
    \[
        \prob \big( \, \sosdeg_{2d}(F) > 2k \mid F \in \pos_{n,2d} \, \big) \le \min \left\{ 1, \frac{C}{k^\ell} \right\}
    \]
    for all $k \geq k_0$.
\end{theorem}
In the proof of \Cref{thm:sosdeg} from \Cref{thm:sosdeg_prob}, performed in \Cref{sec:sosdeg_error}, we will explicitly upper bound the moments of order $m$ in terms of $m, C, k_0$ and $\ell$.

\subsection{Further optimizations}
To simplify the exposition, the results presented in this paper are (deliberately) not optimized. As mentioned, the goal of this manuscript is to show that existing error bounds for the SOS hierarchy in the worst-case and generic regimes can be combined in a conceptually simple way to obtain error bounds in expectation. In particular, we have chosen:
\begin{enumerate}
    \item not to track the explicit dependence on $n, d$ of the constants appearing in our main theorems;
    \item not to present the best possible exponents in the probabilistic upper and lower bounds of~\Cref{THM:sos_error_prob_upper} and \Cref{THM:sos_error_prob_lower}, respectively.
\end{enumerate}

For point (1), it is important to remark that the dependence on $n$ and $d$ of the constants is affected by the chosen probability distribution. One can therefore fix a probability distribution (the Kostlan one being the most natural choice), and only then make the dependence on $n$ and $d$ explicit.

For point (2), we have the following improved result with proof certified by \texttt{Lean}.

\begin{theorem}[\lean{}]
    \label{thm:sos_error_expo32}
    Let $n\ge 4$ and $d \ge 2$. Let $F \in \mR_{n, 2d}$ be a Kostlan polynomial. There exist $k_0 \in \N$ and $L, C_1$, $C_2 > 0$ depending on~${n, d}$, such that
    \[
        \frac{C_2}{k^{32}} \le \expec \big[ \, \err_k(F) \, \big] \le C_1 \cdot \frac{ (\log k)^L}{k^{32}}
    \]
    for all $k \geq k_0$.
\end{theorem}
The proof of the lower bound in \Cref{thm:sos_error_expo32} is similar to the one in \Cref{thm:sos_error}, as it only requires an optimization of the proof strategy already discussed in \Cref{sec:proof_prob_lower}. On the other hand, the proof of the upper bound in \Cref{thm:sos_error_expo32} requires significant additional techniques compared with that of \Cref{thm:sos_error}. We will include the proof of \Cref{thm:sos_error_expo32} in a future updated version of this manuscript.

\subsection{Related work}
The Kostlan distribution, and more generally the probabilistic approach to real forms, originates from the study of topological properties of real algebraic sets. The probabilistic approach is necessary for instance because, beyond cases with small degree, a complete classification of the isotopy types of real projective hypersurfaces rapidly becomes prohibitive, due to the exponentially many possibilities \cite{Orevkov2000}. The literature in particular focuses on the asymptotic study when the degree is large compared to the number of variables, see e.g. \cite{Kostlan2002,gayetExponentialRarefactionReal2011,diattaLowDegreeApproximationRandom2022, anconaExponentialRarefactionMaximal2022, lerarioMaximalTypicalTopology2024}.

On the other hand, in this work we fix both the dimension $n$ and the degree $2d$. Our key technical computation is an estimation on the number of real critical points of a Kostlan polynomial, where the smallest singular value of the spherical Hessian is small, see \Cref{SEC:anticoncentration}. This computation is very close to the works \cite{AuffingerBenArous2013,Auffinger2012}, where the authors compute (for $n \to \infty$ and $d$ fixed) the expected number of critical points of a Kostlan polynomial with fixed index. Notice that the expected number of local minima is a particular case of this. In this regard, it is natural to mention Nicolaescu's study of the expected number of critical points of sums of spherical harmonics \cite{Nicolaescu2010spheres},  and Breiding's work \cite{Breiding2019}, where a formula for the expected value of the number of all real critical points of a Kostlan polynomial is provided. The latter number is also equal to the expected number of real eigenvalues of a random real symmetric tensor. The expected number of real eigenvalues for a non-symmetric real tensor was computed in \cite{Breiding2017}, while the asymptotic growth for the symmetric case (again, for $n \to \infty$) appears already in \cite{Auffinger2012}. Over the complex numbers, the number of eigenvalues of a \emph{generic} tensor is constant, and it has been determined in \cite{FornaessSibony1994, Cartwright2013}. Moreover, for some real tensors all eigenvalues are real \cite{Kozhasov2018}. 

The main novelty of our work is to use these ideas to study positive polynomials and the SOS hierarchy. This approach has only been touched upon in the literature. Blekherman \cite{Blekherman2006} compares the area of a section of the nonnegative and homogeneous SOS cones when the number of variables $n$ grows to infinity. Blekherman's approach has been generalized and improved, see e.g. \cite{blekhermanSymmetricNonNegativeForms2021,klepCrosspositiveLinearMaps2026} and references therein. However, this specific approach is not helpful in our Gaussian setup with a fixed number of variables and degree. More closely related is \cite{Blekherman2004}. There, instead of using sums of squares of arbitrary forms, the author studies forms of degree $2d$ which can be represented as sums $2k$-powers of \emph{linear} forms after multiplication by $\norm{\x}_2^{2k-2d}$ (compare with the second definition of $\sos_k$ in the introduction). The volume of a section of the convex cone $K(2k)$ of such forms is compared with the nonnegative cone in \cite[Thm.~7.8]{Blekherman2004}. Clearly we have $K(2k) \subset \Sigma_{2k}$, and thus we could use Blekherman's results to get bounds for the average-case quantities we are interested in. However, this approach leads to bounds for the average-case which are worst than the worst-case ones already available for the SOS-hierarchy.

The error of the SOS hierarchy for random homogeneous polynomials on the sphere has also been studied in the theoretical computer science community, in the language of tensor norms. 
Most closely related to our work are \cite{Montanari2014, HopkinsShiSteurer2015,RandomTensorsOnSphere,RaghavendraRaoSchramm:GaussianSOS}. However, we note that the bounds obtained there are not directly comparable to ours: the key distinction is that these works consider the regime where $n \to \infty$ (as in \cite{Blekherman2006}) and the level $k$ of the SOS hierarchy is $k = O(n)$, whereas we fix $n$ and let $k \to \infty$.

Finally, let us briefly recall the main results for the worst-case analysis of the moment-SOS hierarchy. For a complete literature review we refer the reader to \cite{LaurentSlot2026,blomenhofer2026optimaldegreeboundssumofsquares}. A systematic study of the convergence rate of the moment-SOS hierarchy over arbitrary semialgebraic sets began in \cite{Schweighofer2004}, and culminated in the recent research announcement \cite{blomenhofer2026optimaldegreeboundssumofsquares}. For the special case of homogeneous polynomials on the sphere, subsequent works of Reznick~\cite{reznick1995uniform}, Doherty-Wehner~\cite{doherty2012convergence} and Fang-Fawzi~\cite{fang2021sum} show that $\err_k(F) = O(1 / k^2)$. 
This upper bound was improved to $O(1 / k^4)$ in \cite{blomenhofer2026optimaldegreeboundssumofsquares}, where a matching lower bound is also presented. Thus, the worst-case dependence of $\err_k(F)$ on $k$ is now fully understood.

All these results apply to all homogeneous polynomials: they give upper bounds for the error in the worst case. A different approach is taken in \cite{BachRudi2023}, where Bach-Rudi prove that, for generic trigonometric polynomials with non-degenerate unique global minimizer on the torus, the moment-SOS hierarchy converges at least almost-exponentially. The precise asymptotic bound depends on the \emph{conditioning} of the polynomial. This latter result by Bach-Rudi is especially relevant for us: we will adapt it to determine the probabilistic behavior of $\err_{k}(F)$ by upper bounding the probability that the condition number of $F$ is  very small.

\subsection*{Organization of the manuscript} In \Cref{sec:overview}, we summarize the proof strategies for our main results. \Cref{sec:independence_ov} explains why we can deduce all our results, which are stated for arbitrary Gaussian measures, from the special Kostlan distribution. \Cref{sec:upper_bound_ov} explains the proof of \Cref{THM:sos_error_prob_upper} and the upper bound in \Cref{thm:sos_error}.
\Cref{sec:lower_bound_ov} explains the proof of \Cref{THM:sos_error_prob_lower} and the lower bound in \Cref{thm:sos_error}. Finally, in \Cref{sec:sosdeg_ov} we explain how to deduce \Cref{thm:sosdeg,thm:sosdeg_prob} from the previous results. 

In \Cref{sec:background}, we summarize the relevant background material, in particular about orthogonal invariant probability distribution on the space of forms (\Cref{sec:random_model}) and on the existing bounds for the error of the SOS hierarchy (\Cref{SEC:existingbounds}).

\Cref{sec:independence_general} details why our results are independent from the Gaussian distribution chosen. \Cref{sec:independence} deals with the centered case, while \Cref{sec:smoothed} deals with the non-centered case, which gives the extension of our results to the smoothed analysis context.

In \Cref{sec:sos_error} we prove our main results. \Cref{SEC:anticoncentration} contains an anticoncentration result for the local condition number, which we use in \Cref{sec:proof_prob_upper} to prove \Cref{THM:sos_error_prob_upper}. In \Cref{sec:proof_prob_lower} we prove \Cref{THM:sos_error_prob_lower}, and in \Cref{sec:proof_expec_sos_error} we prove \Cref{thm:sos_error}. The proofs of \Cref{thm:sosdeg,thm:sosdeg_prob} are detailed in \Cref{sec:sosdeg_error}.

\Cref{SEC:BRTransfer,APP:proofs} contain the adaptation of the main result by Bach-Rudi \cite{BachRudi2023} (which is stated using trigonometric polynomials on the torus and uses a condition number at global minimizers) to our spherical setting (using a condition number at all local minimizers).

\section{Technical overview}
\label{sec:overview}
In this section, we give an overview of the central ideas used in the proofs of our main results. 

\subsection{Independence from the Gaussian distribution and smoothed analysis}
\label{sec:independence_ov}
We begin by remarking that our results do not depend on the centered Gaussian distribution on $\mR_{n,2d}$ chosen, see \Cref{sec:independence}. The proof is based on \Cref{lem:prob_independence}, which follows from a simple manipulation of Gaussian probability density functions, and from the fact that the function $\err_k$ is positively homogeneous. This implies that, except for the constants $C,c,C_1, C_2$, the results in \Cref{thm:sos_error,THM:sos_error_prob_upper,THM:sos_error_prob_lower,thm:sosdeg,thm:sosdeg_prob} are independent of the chosen probability distribution.

Therefore, we are able to pick the most convenient probability distribution on $\mR_{n,2d}$ to prove our results. We choose to work with the \emph{Kostlan distribution}, which is induced by the Bombieri-Weyl inner product, see~\Cref{EQ:Kostlan}. This is an orthogonal invariant probability distribution (see \Cref{sec:random_model} for details), and is the most widely used in random real algebraic geometry.

Using again manipulations of the Gaussian probability density function, we can also adapt our computations to the non-centered case, see \Cref{sec:smoothed}. This in particular shows that \Cref{thm:sos_error} can be used to obtain a \emph{smoothed analysis} of the SOS hierarchy (see \Cref{sec:smoothed} for more details).
\subsection{Upper bound: proof idea for \Cref{THM:sos_error_prob_upper}}
\label{sec:upper_bound_ov}
In this section we assume $n\ge 3$ and $d \ge 2$. Let $F \in \mR_{n,2d}$ be a Kostlan polynomial.
To prove~\Cref{THM:sos_error_prob_upper} (which also implies the upper bound in \Cref{thm:sos_error}, see \Cref{sec:proof_expec_sos_error}), we need to show that $\err_k(F) = O(k^{-\infty})$ with probability at least $1 - \mathrm{poly}(1/k)$. A promising starting point is the next theorem (which follows by adapting results of Marshall~\cite{Marshall2009} or Nie~\cite{Nie2014} to our spherical setting) showing that the error of the  SOS hierarchy is zero after finitely many steps under a generic second-order sufficiency condition.
\begin{theorem}[\cite{Marshall2009,Nie2014}] \label{THM:finite}
Let~$F \in \mR_{n,2d}$. Suppose that the spherical Hessian $\Hess F$ is positive definite at each global minimizer of $F$ on $S^n$.\footnote{By compactness of $S^n$, this implies in particular that $F$ has finitely many global minimizers.} Then, there is a $k_0 =k_0(F) \in \N$ such that $\err_k(F) = 0$, i.e., such that $\sos_k(F) = F_{\min}$, for all $k \ge k_0$.
\end{theorem}
The condition of~\Cref{THM:finite} holds with probability $1$. 
We may conclude directly that~$\err_k(F) = 0$ with probability $1-o(1)$ as $k \to \infty$. In light of the worst-case upper bound of~\Cref{THM:worstcase}, this also implies that the expected error $\expec[\err_k(F)] = o(1/k^4)$ as $k \to \infty$.
Beyond this, \Cref{THM:finite} gives no quantitative information: the problem is that the degree $k_0(F)$ of finite convergence cannot be bounded uniformly in $n, d$ and $\|F\|_\infty = \max_{\x \in S^n} \abs{F(\x)}$ (or any other norm). To obtain a quantitative result, one needs to introduce an additional invariant. 

A natural choice is the \emph{global condition number}
\begin{equation}\label{EQ:conditioning_global}
    \conglb{F} := \min_{\x \in S^{n}} \{ \lambda_{\min} \big( \Hess F(\x) \big): \x \text{ is a global minimizer of $F$ on $S^{n}$} \},
\end{equation}
where $\lambda_{\min}(\cdot)$ denotes the smallest eigenvalue. Indeed, $F$ satisfies the condition of~\Cref{THM:finite} if and only if $\conglb{F} > 0$. However, this invariant is not strong enough: the degree of finite convergence is unbounded even among~$F$ with $\conglb{F} \geq 1$ \footnote{For example, one can take $F_\delta (\x, t) = \widetilde{\CL}(\x, t) + \delta \norm{\x}_2^2(\norm{\x}_2^2 + t^2)$, similarly to what is done in \Cref{sec:proof_prob_lower}: one can verify that $\conglb{F_\delta/(2\delta)} = 1$, and that the level of finite convergence is arbitrarily large as $\delta \to 0$. For more examples of this phenomenon, we refer the reader to \cite{baldi2026conjecturesrealalgebrapolynomial}.}.
In~\cite{BachRudi2023},
Bach-Rudi propose a stronger invariant. Reinterpreting and summarizing their work (cf. \Cref{SEC:BRTransfer} for more details), they set 
\[
\conBR{F} \coloneqq \min \left\{ \conglb{F}, \,
\beta_F\right\},
\]
where $\beta_F > 0$ must be chosen such that $F(\x) - F_{\min} \geq \beta_F$ for all $\x \in S^n$ sufficiently far away from every global minimizer. Then, they show that, for every normalized $F$ (i.e. $\BW{F} =1$) and $M > 0$,
\begin{equation} \label{EQ:overviewBR}
    \err_k(F) \lesssim  (\conBR{F} \cdot k)^{-M}.
\end{equation}
Note that this bound is meaningful only when $\conBR{F} \gg 1/k$. To obtain a probabilistic upper bound on $\err_k(F)$, we should therefore upper bound the probability that $\conBR{F}$ is close to zero. More precisely, to prove that $\err_k(F) = O(k^{-\infty})$ with probability at least $1 - \mathrm{poly}(1/k)$, it would suffice to show that
\[
    \prob(\conBR{F} \leq t) = O(t^\gamma) \quad \text{as } t \to 0
\]
for some fixed $\gamma > 0$.
Unfortunately, this type of \emph{anticoncentration} appears to be very hard to prove for $\conBR{F}$. The issue is that the parameter $\beta_F$ (i.e., the uniform lower bound on $F - F_{\min}$ away from global minimizers) is a global quantity, which cannot be controlled in terms of the local behavior of $F$ at its global minimizers.

In this paper, we consider instead the \emph{local} condition number
\begin{equation}\label{EQ:conditioning}
    \con{F} := \min_{\x \in S^{n}} \{ \lambda_{\min} \big( \Hess F(\x) \big): \x \text{ is a local minimizer of $F$ on $S^{n}$} \}.
\end{equation}
Note that $\con{F} \leq \conglb{F}$ by definition. The key advantage of $\con{F}$ over the invariant of Bach-Rudi is that $\con{F}$ is defined solely in terms of the Hessian of $F$, whose entries follow a known Gaussian distribution. It is still a powerful enough invariant to show superpolynomial error bounds. Namely, for all normalized $F$ and $M > 0$, we have that
\begin{equation} \label{EQ:overviewBRmodified}
    \err_k(F) \lesssim  \big((\con{F})^{3} \cdot k\big)^{-M}.
\end{equation}
Proving~\eqref{EQ:overviewBRmodified} requires only minor modifications to the proof of Bach-Rudi, which we outline in~\Cref{SEC:BRTransfer}. Note that this does come at the cost of introducing the factor $3$ in the exponent of the condition number.

To finish our proof, we have to establish strong enough anticoncentration of $\con{F}$ at zero. Concretely, we will show in \Cref{PROP:anticoncentration} that
\begin{equation} \label{EQ:overview:anticoncentration}
    \prob(\con{F/\BW{F}} \leq t) = O(t^2).
\end{equation}
The main tool we use to do so is the \emph{Kac-Rice formula}~\cite[(12.1.4)]{AdlerTaylor2007} for counting the expected number of local minima of a smooth function satisfying some threshold condition.
For us, the threshold  will be the least eigenvalue of the spherical Hessian: we write $N_t(F)$ for the number of local minima of $F$ on~$S^n$~for which~$0<\lambda_{\min} \big(\Hess F(\x)\big) < t$.
Fix any point $\mathbf{a} \in S^n$. Write $H = \Hess F (\mathbf{a})$ and $G = \spgrad F(\mathbf{a})$ for the spherical Hessian and gradient of $F$ evaluated at any fixed $\mathbf{a} \in S^n$, respectively.
As the Kostlan distribution is orthogonally invariant, the random variables $H$ and $G$ do not depend on the chosen point $\mathbf{a}$.
Therefore, the Kac-Rice formula for computing $\expec[N_t(F)]$ simplifies to evaluation of a single \emph{conditional} expectation:
\[
\expec[N_t(F)] = \frac{\vol(S^n)}{(4\pi d)^{n/2}} \cdot \,\expec\!\left[|\det H| \cdot \mathbbm{1}_{\{0< \lambda_{\min}(H) < t\} } \, \mid  G = 0 \, \right].
\]
Moreover, the spherical Hessian $H$ and gradient $G$ of a Kostlan polynomial are independent random variables {(this follows, e.g., using orthogonal invariance and the orthogonality of the monomial basis)}. 
This allows us to drop the conditioning in the expectation above, that is,
\[
\expec\!\left[|\det H| \cdot \mathbbm{1}_{\{0< \lambda_{\min}(H) < t\} } \, \mid  G = 0 \, \right] = \expec\!\left[|\det H| \cdot \mathbbm{1}_{\{0< \lambda_{\min}(H) < t\} }\, \right].
\]
The matrix $H$ has known distribution $ \sqrt{2d(2d-1)} \cdot W - 2d \,\normal \cdot \Id_n$, where the $n\times n$ matrix $W$ is drawn from a Gaussian Orthogonal Ensemble (see e.g. \cite{taoTopicsRandomMatrix2012}). Using this, it is possible to show that
\[
\expec[N_t(F)] = \frac{\vol(S^n)}{(4\pi d)^{n/2}}\cdot \expec\!\left[|\det H| \cdot \mathbbm{1}_{\{0<\lambda_{\min}(H) < t\} }\, \right] =  O(t^2).
\]
Finally, it follows (see \eqref{eq:27} and \Cref{PROP:anticoncentration} for the precise formulation)
\[
    \prob(\con{F/\BW{F}} \leq t) \lesssim \prob(N_t(F) \geq 1) \leq \expec [N_t(F)] = O(t^2).
\]

To prove the upper bound of~\Cref{THM:sos_error_prob_upper}, it remains to combine~\eqref{EQ:overviewBRmodified} and~\eqref{EQ:overview:anticoncentration}. Fix $0<\alpha < 1/3$, and set $t = 1/k^\alpha$. For any $K > 0$, we can apply~\eqref{EQ:overviewBRmodified} with large enough $M$ to obtain $\err_k(F/\norm{F}) \lesssim 1/k^{K}$ for all $F \in \mR_{n,2d}$ with~$\con{F/\norm{F}} \geq t$. Then, we may use~\eqref{EQ:overview:anticoncentration} to conclude that
\[
\prob\left(\err_k(F) \lesssim \frac{\norm{F}}{k^{K}}\right) \geq \prob(\con{F/\norm{F}} \geq t) \geq 1-ct^2 = 1 - c/k^{2\alpha}.
\]

\subsection{Lower bound: proof idea for \Cref{THM:sos_error_prob_lower}}
\label{sec:lower_bound_ov}
In this section we assume $n\ge 4$ and $d \ge 2$. To derive the lower bound of~\Cref{THM:sos_error_prob_lower} (which also implies the lower bound in \Cref{thm:sos_error}, see \Cref{sec:proof_expec_sos_error}), a simple idea is to start with a fixed hard instance~$F_{\rm hard} \in \mR_{n,2d}$, for which $\err_k(F_{\rm hard}) = \Omega(1/k^\alpha)$ for some $\alpha > 0$. Since the function $\err_k$ is Lipschitz (see \Cref{prop:lip}), all $F \in \mR_{n,2d}$ in a small neighborhood of $F_{\rm hard}$ must satisfy approximately the same error bound: if $\norm{F - F_{\rm hard}} = O(1/k^\alpha$) then $\err_k(F) = \Omega(1/k^\alpha)$. Then one can note that, for any Gaussian distribution $\prob$ on $\mR_{n,2d}$, there is a $c > 0$ such that
\[
    \prob( \norm{F - F_{\rm hard}} \leq t) \geq ct^{\mathrm{dim}(\mR_{n,2d})} \quad (0 < t \leq 1).
\]
Putting things together, we get that
\[
\prob(\err_k(F) \gtrsim \frac{1}{k^\alpha}) \gtrsim \prob( \norm{F - F_{\rm hard}} \lesssim \frac{1}{k^\alpha}) \approx \frac{1}{k^{\alpha \cdot \mathrm{dim}(\mR_{n,2d})}}.
\]
The drawback of this approach is that the exponent obtained in this way depends on $\dim(\mR_{n,2d})$. To obtain a lower bound independent of $n$ and $d$ we then modify the previous strategy.

The problem is that the codimension of the singleton $\{ \, F_{\rm hard} \}$ in $\mR_{n,2d}$ depends on $n$ and $d$. If, instead of a single hard instance, we could construct a family of hard instances of \emph{constant} codimension $c$ (independent of $n$ and $d$) with the same lower bound $\Omega(1/k^\alpha)$ for $\err_k$, then the volume of a small tubular neighborhood around these hard instances will be of the order $t^c$. Since $\err_k$ is Lipschitz (see \Cref{prop:lip}), in this small tubular neighborhood the error function is still lower bounded by $\Omega(1/k^\alpha)$, and we can deduce that $\prob(\err_k(F) \gtrsim {1}/{k^\alpha}) \gtrsim {1}/{k^{\alpha c}}$, concluding the proof.

We carry out this program by starting from the Choi-Lam form $\CL(x_0, \dots , x_3)$. When interpreted as a form $\widetilde{\CL} \in \mR_{4,4}$, with one additional dummy variable, the Choi-Lam form is an example of hard instance as above with $\alpha = 4$, see \Cref{THM:worstcaselowerbound}. The Choi-Lam form generates an extreme ray in $\overline{\pos_{4,4}}$, see \cite{Choi1977}. For technical reasons, this is not desirable, and hence we perturb $\widetilde{\CL}$ as in \Cref{lem:seed}, by adding a small multiple of $Q_{3,4}= (x_0^2+\dots + x_3^2)^2$. We then obtain another hard instance $\widetilde{\CL}+\delta Q_{3,4}$, still satisfying $\alpha=4$ as above, but living in the relative interior of a proper face of smaller codimension of the nonnegative cone~$\overline{\pos_{4,4}}$. The two important properties of this perturbation are:
\begin{enumerate}
    \item  $\widetilde{\CL}+\delta Q_{3,4}$ has a \emph{unique} pair of antipodal global minimizers (which are $(0,0,0,0, \pm 1)$); and
    \item the spherical Hessian of  $\widetilde{\CL}+\delta Q_{3,4}$ at the unique pair of global minimizers is \emph{not} positive definite.
\end{enumerate}
The latter property ensures that \Cref{THM:finite} does not apply; the former property allows us, together with the quartic growth of $\widetilde{\CL}+\delta Q_{3,4}$ away from $(0,0,0,0, \pm 1)$, to prove that $\alpha =4$ also for $\widetilde{\CL}+\delta Q_{3,4}$. In particular, $\widetilde{\CL}+\delta Q_{3,4}$ does not have a SOS representation.

We then extend $\widetilde{\CL}+\delta Q_{3,4}$ to a form $H_0$ satisfying the same properties for arbitrary $n \ge 4$ and $d \ge 2$:
\begin{equation*}
H_0\ \coloneqq \ Q_{n,2d-4}\bigl(\widetilde{\CL}+\tfrac\delta2 Q_{3,4}\bigr)+Q_{n,2d-2} (Q_{n,2}-Q_{4,2}) \in \overline{\pos_{n,2d}}.
\end{equation*}
The factor $Q_{n,2d-4}$ simply increases the degree and number of variables, while the extra term $Q_{n,2d-2} (Q_{n,2}-Q_{4,2})$ ensures that the unique pair of global minimizers of $H_0$ is $(0,0,0,0, \pm 1, 0 ,\dots ,0)$. Finally, we replace $\delta$ by $\tfrac\delta2$ to allow perturbations from $\mathcal{W}$ defined below to be in both directions, and to retain the same lower bound for the error function, see \Cref{lem:restrict}.

Therefore, we have a hard instance $H_0 = F_{\rm hard} \in \overline{\pos_{n,2d}} \subset \mR_{n,2d}$ living in a proper face of small codimension. We then partition $\mR_{n,2d} = \mathcal{U} \oplus \mathcal{V} \oplus \mathcal{W}$, where each subspace is generated by certain monomials, and where $\dim \mathcal{U} = \dim \mR_{4,4} = 70$ and $\dim \mathcal{V} = 5(n-4)$ (recall that $\dim \mR_{n,2d} = \binom{n+2d}{2d}$). It follows that such subspaces are orthogonal with respect to the Bombieri-Weyl inner product, see \Cref{sec:background}. Moving $F_{\rm hard}$ along $\mathcal{W}$ keeps the hard form within the same face of the nonnegative cone, and perturbations of small magnitude (independent of $k$) keep $\alpha = 4$ for the lower bound for the error function $\err_k$. Similarly, using a small open ball in a submanifold of the orthogonal group $\textbf{O}(n+1)$ having the same dimension as $\mathcal{V}$, we construct rotations of small magnitude (independent of $k$, as before) which preserve the same lower bound for the error function.

The set of hard instances constructed above has dimension $\dim \mathcal{V} + \dim \mathcal{W}$, and it is transverse to $\mathcal{U}$. Since the error function is Lipschitz (see \Cref{prop:lip}), perturbing along $\mathcal{U}$ using forms of size $ck^{-4}$ for sufficiently small $c>0$, preserves the lower bound $\Omega(1/k^4)$ for $\err_k$. Hence, in this way we construct an open set (in $\mR_{n,2d}$) whose volume decreases as $1/k^{4\cdot70}$ for $k \to \infty$, such that the error function is $\Omega(1/k^4)$ on this open set, concluding the proof of the theorem. Since the norm of the forms constructed above is uniformly bounded, we also get the factor $\BW{F}$ in \Cref{THM:sos_error_prob_lower}.

\subsection{The sums of squares degree function} 
\label{sec:sosdeg_ov}
We then adapt our probabilistic study of the error function $\err_k$ to $\sosdeg_{2d}$.

We first deduce \Cref{thm:sosdeg_prob} from \Cref{thm:sos_error}. We write our Kostlan polynomial $F \in \mR_{n,2d}$ as $F = G + \xi \frac{\norm{\x}_2^{2d}}{\kappa}$, where $\kappa$ is the Bombieri-Weyl norm of $\norm{\x}_2^{2d}$, $\xi \sim N(0,1)$, and $G$ is orthogonal to $\norm{\x}_2^{2d}$ with respect to the Bombieri-Weyl inner product ($G$ and $\xi$ are independent random variables). The direction $\norm{\x}_2^{2d}$, namely the direction of the constant polynomial on $S^n$, is the one used to define the SOS hierarchy. It is also clear that $\err_k(F) = \err_k(G)$. We then turn the conditional probability
\[
    \prob(\sosdeg_{2d}(F) > 2k \mid F \in \pos_{n,2d}) = \frac{\prob(\sosdeg_{2d}(F)> 2k \,\land \, F \in \pos_{n,2d} )}{\prob(F \in \pos_{n,2d} )}
\]
into a probabilistic statement about $G$ and $\xi$, to deduce the tail bound in \Cref{thm:sosdeg_prob} from the upper bound for $\expec[ \err_k(F)]$ in \Cref{thm:sos_error}.

Finally, we can prove \Cref{thm:sosdeg} from \Cref{thm:sosdeg_prob} using the upper bound of the expectation of a nonnegative random variable in terms of the integral of the tail probability.

\section{Background}\label{sec:background}

Let $n \geq 2$, and fix $d \in \N$. As in \Cref{sec:notations}, we write $\R[\x] = \R[x_0,x_1, \ldots, x_n]$ for the ring of $(n+1)$-variate real polynomials, $\R[\x]_{\leq d} \subseteq \R[\x]$ for the space of polynomials of degree at most $d$, and finally $\mR_{n,d} = \R[\x]_{d}$ for the space of homogeneous polynomials (or \emph{forms}) of degree $d$.
A form $F\in \mR_{n,d}$ can be written in the basis of monomials of degree $d$ as
\begin{align}\label{eq:monomial}
F = \sum_{|\alpha| = d} F_\alpha \x^\alpha, \quad F_\alpha \in \R.
\end{align}
The differential of the restriction $f=F|_{S^n}$ of $F\in \mR_{n,d}$ to the unit $n$-sphere at $\x\in S^n$ is the restriction of the differential of $F$ to $T_{\x}S^n$ that is identified with $\x^{\perp}=\{\mathbf{v}\in \R^{n+1}: \mathbf{v}^{\mathsf T} \x=0\}$, that is, $\spgrad f (\x) = \nabla F(\x)|_{\x^{\perp}} $.
Analogously, the (spherical) Hessian of $f=F|_{S^n}$ at $\x \in S^n$ is a bilinear form $\Hess f (\x): T_{\x} S^n\times T_{\x} S^n\rightarrow \R$, given as
\begin{align}\label{eq:Hessian}
    \Hess f (\x)(\mathbf{v}_1,\mathbf{v}_2)\ =\ \mathbf{v}_1^{\mathsf T}\nabla^2_{\x} F\, \mathbf{v}_2- d F(\x)\, \mathbf{v}_1^{\mathsf T}\mathbf{v}_2,\quad \mathbf{v}_1,\mathbf{v}_2\in \x^{\perp}=T_{\x}S^n,
\end{align}
where $\nabla_{\x}^2 F=\left(\frac{\partial^2 F}{\partial x_i \partial x_j}(\x)\right)_{i,j=0}^n$ is the Hessian of $F$ at $\x\in S^n$.

Given any inner product $\langle \cdot \,,\, \cdot\rangle$ on $\mR_{n,d}$ with induced norm $\norm{ \, \cdot \,}^2 = \langle \cdot \,,\, \cdot\rangle$, an associated (centered, non-degenerate) Gaussian probability measure on~$\mR_{n,d}$ is defined as
\begin{align}\label{eq:Gaussian}
    \prob (A) \coloneqq \frac{1}{(2\pi)^{N/2}}\int_A \exp(-\frac{\norm{F}^2}{2}) \dd F
\end{align}
where $N = \dim \mR_{n,d}$, $\dd F$ is the Lebesgue measure on $\mR_{n,d}$ induced by $\langle \,\cdot\, {,} \,\cdot\, \rangle$, and $A \subseteq\mR_{n,d}$ is any measurable set. Notice that the functions $\err_k$ and $\sosdeg_{2d}$ are both measurable.

\subsection{Orthogonal invariant distributions}
\label{sec:random_model}
The orthogonal group $\textbf{O}(n+1)$ naturally acts on $S^n$. We have an induced action on $\mR_{n,d}$ defined as $g \cdot F \coloneqq F \circ g^{-1}$ for $g \in \textbf{O}(n+1)$ and $F \in \mR_{n,d}$. The inner product $\langle \, \cdot \, {,} \,\cdot\, \rangle$ is $\textbf{O}(n+1)$-invariant if and only if $\prob$ is $\textbf{O}(n+1)$-invariant (i.e. $\prob (g \cdot A) = \prob (A)$ for all $g \in \textbf{O}(n+1)$ and $A \subseteq\mR_{n,d}$ measurable).
We now recall the construction of the most prominent $\textbf{O}(n+1)$-invariant distribution on $\mR_{n,d}$ due to Kostlan \cite{Kostlan2002}.
It is induced by the $\textbf{O}(n+1)$-invariant \emph{Bombieri-Weyl} product on $\mR_{n,d}$ (also known, up to a factor $d!$, as \emph{apolar} \cite{Meyer1883, RanestadSchreyer2000} or \emph{Fischer} product \cite{Fischer1918, NewmanShapiro1966}) that is given by
\begin{align}\label{eq:BW}
    \langle F,G \rangle_{\rm BW} = \sum_{\vert \alpha\vert=d} {d \choose \alpha}^{-1} F_\alpha G_\alpha, \quad F=\sum_{\vert\alpha\vert=d} F_\alpha \x^{\alpha},\ G=\sum_{\vert\alpha\vert=d} G_\alpha \x^{\alpha},
\end{align}
with respect to the monomial representation \eqref{eq:monomial} of forms.
The $\textbf{O}(n+1)$-invariance of this product follows from its integral representation (see \cite{Bargmann1961,NewmanShapiro1966})
\begin{align}
    \langle F,G\rangle_{\rm BW}\ =\ \frac{1}{d!\pi^{n+1}} \int_{\mathbb{C}^{n+1}} F(\mathbf z) \overline{G(\mathbf z)}\, e^{-\norm{\mathbf{z}}_2^2} \textrm{\normalfont{d}}V(\mathbf z),
\end{align}
where $\textrm{d}V$ is the Lebesgue measure on $\mathbb{C}^{n+1}$.
Then, the \emph{Kostlan polynomial} $G \in \mR_{n,d}$ can be given by
\begin{equation}\label{EQ:Kostlan}
G = \sum_{|\alpha| = d} \xi_\alpha {\binom {d}\alpha}^{1/2} \x^\alpha,
 \qquad \xi_\alpha\stackrel{\rm iid}{\sim}N(0,1),
\end{equation}
where $N(0, 1)$ denotes the standard Gaussian distribution on $\R$.

\begin{remark}
    Another example of $\mathbf{O}(n+1)$-invariant Gaussian distribution on $\mR_{n,d}$ is the Gaussian distribution induced by the $L^2(S^n)$-product that is the most natural in harmonic analysis on $S^n$ (see \cite[Ch. IV]{SteinWeiss1971}). It is given as
\begin{align}\label{eq:L^2}
    \langle F, G\rangle_{L^2(S^n)} = \frac{1}{\textrm{vol} (S^n)} \int_{S^n} F(\x)G(\x) \,\textrm{\normalfont{d}}S^n(\x),\quad F,G\in \mR_{n,d},
\end{align}
where $\textrm{d}S^n$ is the volume form of $S^n$  induced by the standard Riemannian metric and $\textrm{vol}(S^n)$ is its volume.
\end{remark}

Kostlan \cite{Kostlan2002} characterized all $\mathbf{O}(n+1)$-invariant inner products on $\mR_{n,d}$ as weighted sums of $L^2(S^n)$-products restricted to spaces of harmonic forms in $\mR_{n,d}$. 

For future reference, we also prove the following lemma, which shows why the Kostlan distribution is particularly adapted to the study of positive and nonnegative forms.

\begin{lemma}
The Bombieri-Weyl distance from a positive definite form $F\in \pos_{n,2d}$ to the boundary $\partial \pos_{n,2d}$ (which is equal to the set of nonnegative forms with a zero on $S^n$) equals $F_{\min}=\min_{\vb x\in S^n} F(\vb x)$.
{A nonnegative form $F^*\in \partial \pos_{n,2d}$ minimizing the distance is $F^*(\x)=F(\x)-F_{\min} \cdot (\x_{\min}^\top\x)^{2d}$, where $\vb{x}_{\min}\in S^n$ is a global minimizer of $F$ on $S^n$.}
\end{lemma}

\begin{proof}
    By \cite[Thm. 4.2]{Raffalli2014} the Bombieri-Weyl distance of $F\in \mP_{n,2d}$ to the semialgebraic set $\Xi_{2d}\subset \mR_{n,2d}$ consisting of degree $2d$ forms with a singular point in $S^n$ equals
    \begin{equation*}
        \textrm{dist}_{\textrm{BW}}(F,\Xi_{2d})\ =\ \min_{\vb x \in S^n} \vert F(\vb x)\vert\ =\ F_{\min}\ =\ F(\vb{x}_{\min}),
    \end{equation*}
    where $\vb{x}_{\min} \in S^n$ is a minimizer of $F|_{S^n}$.
Since  the form $F^*=F-F_{\min} (\x_{\min}^\top\x)^{2d}\in \partial \pos_{n,2d}$ is nonnegative on $S^n$ with a real zero at $\vb{x}_{\min}\in S^n$, and since $\textrm{dist}_{\textrm{BW}}(F,F^*)=\Vert F-F^*\Vert_{\textrm{BW}}=F_{\min} \Vert(\x_{\min}^\top\x)^{2d}\Vert_{\textrm{BW}}=F_{\min}$, the claim follows.
In the last step we used the well-known reproducing property $\langle (\vb{a}^\top \x)^{2d}, F\rangle_{\textrm{BW}} =F(\vb{a})$ for $\vb{a}\in \R^{n+1}$, see \cite{Bargmann1961}, which implies that $\Vert(\x_{\min}^\top\x)^{2d}\Vert_{\textrm{BW}} = \norm{\x_{\min}}_2^{2d}=1$.
\end{proof}
\subsection{Existing error bounds for the SOS hierarchy}
\label{SEC:existingbounds}
We recall some existing error bounds for the SOS hierarchy, which will both be needed in the proofs of our results. 

First, we have a matching upper and lower bound in the worst-case regime. These are both part of the results of~\cite{blomenhofer2026optimaldegreeboundssumofsquares}, but they are not explicitly stated there (instead, they are part of an accompanying repository of \texttt{Lean} code). The upper bound is as follows:
\begin{theorem}[{\cite{blomenhofer2026optimaldegreeboundssumofsquares}} \textbar ~\lean{}]
\label{THM:worstcase}
Let $n ,d \in \N$.
There exist $k_0 \in \N$ and $C > 0$ depending on $n$ and $d$, such that
    \[
    \err_k(F) \leq C \cdot \frac{ \|F\|_\infty}{k^4}
\]
for all $F \in \mR_{n,2d}$ and $k \ge k_0$. Moreover, since $\mR_{n, 2d}$ is a finite-dimensional vector space, this bound holds for any choice of norm on $\mR_{n, 2d}$ (but with a constant $C_{n,d} > 0$ depending on this choice).
\end{theorem}

For the lower bound, consider the \emph{Choi--Lam form}
\[
    \CL(\x) \coloneqq x_3^4+x_0^2x_1^2+x_1^2x_2^2+x_2^2x_0^2-4x_0x_1x_2x_3.
\]
It is known that $\CL \in \mR_{3, 4}$ is globally nonnegative, but not a sum of squares~\cite{Choi1977}.
On the other hand, $\CL$ lies in the preordering of $S^3$ (that is, $\CL$ agrees with a sum of squares on $S^3$), since
\begin{equation}\label{eq:Q.CL}
\begin{aligned}
(x_0^2+x_1^2+x_2^2+x_3^2)\CL &=\bigl(x_2(x_0^2+x_1^2)-2x_3x_0x_1\bigr)^2+x_0^2(x_3^2-x_1^2)^2+x_1^2(x_3^2-x_0^2)^2\\ &\ +(x_3^3-x_0x_1x_2)^2+x_3^2(x_3x_2-x_0x_1)^2+x_2^2(x_3x_0-x_1x_2)^2+x_2^2(x_3x_1-x_0x_2)^2.
\end{aligned}
\end{equation}

To obtain a ``hard instance'' for the SOS hierarchy, we lift $\CL$ to $S^4$ by adding a dummy variable. That is, we consider the form $\widetilde{\CL} \in \mR_{4,4}$ given by
\begin{equation} \label{EQ:liftedCL}
    \widetilde{\CL}(x_0, x_1, x_2, x_3, x_4) = \CL(x_0, x_1, x_2, x_3).
\end{equation}
It turns out that $\widetilde{\CL}$ does not lie in the preordering of $S^4$. In fact, one can show the following:

\begin{theorem}[{\cite{blomenhofer2026optimaldegreeboundssumofsquares}} \textbar ~\lean{}] \label{THM:worstcaselowerbound}
    Consider the form $\widetilde{\CL} \in \mR_{4,4}$ defined in~\Cref{EQ:liftedCL}. There exist $k_0 \in \N$ and $c >0$ such that
    \[
        \err_k(\widetilde{\CL}) \geq \frac{c}{k^4}
    \]
    for all $k \geq k_0$.
\end{theorem}

This bound persists under a small perturbation of $\widetilde{\CL}$ by $Q_{3,4}:=(x_0^2+x_1^2+x_2^2+x_3^2)^2$ as we show now.

\begin{lemma}\label{lem:seed}
There exist $\delta_0>0$, $k_0\in \N$ and $c'>0$ such that 
\[
\err_k(\widetilde{\CL} + \delta Q_{3,4})\ge \frac{c'}{k^4}
\]
for all $k\geq k_0$ and all $\delta\in [0,\delta_0]$.
\end{lemma}

\begin{proof}
Let us denote by $t=x_4$ the ``dummy" variable (the one not explicitly appearing in $\widetilde{\CL}$) and let $q=Q_{3,2}=x_0^2+x_1^2+x_2^2+x_3^2$. 
On the sphere $S^4$, we have $q+t^2=1$ and using the polar angle $\varphi$, we write $t=\cos\varphi$ and $q=\sin^2\varphi$.
For $m\ge 2$, let $T_m\in \R[t]_{\leq m}$ and $U_{m-1}\in \R[t]_{\leq m-1}$ be the Chebyshev polynomials of the first and second kinds, respectively, so that
\[
T_m(\cos\varphi)=\cos m\varphi\quad \text{and} \quad U_{m-1}(\cos\varphi)=\frac{\sin m\varphi}{\sin\varphi}.
\]
Modulo the sphere constraint $q+t^2-1$, the identity $T_m^2+(1-t^2)U_{m-1}^2=1$ reads as
$T_m^2+q U_{m-1}^2\equiv 1$ on $S^4$.
Moreover, $|U_{m-1}|\le m$ on $[-1,1]$, with equality at $t=\pm1$, and
$|U_{m-1}|>m$ outside $[-1,1]$. Hence, by Fekete's theorem (see e.g. \cite{Bruce2000}), $m^2-U_{m-1}^2=(1-t^2)\,\sigma$ for a univariate sum-of-squares polynomial $\sigma \in \R[t]_{\leq 2m-4}$, and thus $m^2-U_{m-1}^2\equiv q\sigma$ modulo $q+t^2-1$.

Let $\Lambda=(U_{m-1}/m)^4\in \R[t]_{\leq 4m-4}$. Then, for every
$a'\in\mathbb R$,
\begin{align}\label{eq:identity}
\widetilde{\CL}-a'+\delta m^{-4}
=\Lambda\,(\widetilde{\CL} + \delta q^2-a')+(1-\Lambda)(\widetilde{\CL}-a')+\delta m^{-4}\big(1-q^2U_{m-1}^4\big),
\end{align}
since $\delta\Lambda q^2=\delta m^{-4}q^2U_{m-1}^4$. Modulo $q+t^2-1$,
\[
1-\Lambda=m^{-4}(m^2-U_{m-1}^2)(m^2+U_{m-1}^2)\equiv m^{-4}\,q\,\sigma\,(m^2+U_{m-1}^2),\qquad
1-q^2U_{m-1}^4\equiv1-(1-T_m^2)^2=T_m^2(1+qU_{m-1}^2).
\]

Let $\widetilde{\CL} +\delta Q_{3,4}-a'\in \mT_{\le 2k}$ with $k\ge2$. Since $\widetilde{\CL}$ and $Q_{3,4}$ both vanish at  $(0,0,0,0,1)\in S^4$ we have $a'\le 0$. In the
identity \eqref{eq:identity}, the first term lies in $\mT_{\le 2k+4m-4}$. The second term is congruent to
$m^{-4}\sigma(m^2+U_{m-1}^2)(q\widetilde{\CL}-a'q)$, which is a sum of squares of degree $4m$ by \eqref{eq:Q.CL} and
 since $a'\le 0$. The third term is congruent to $\delta m^{-4}T_m^2(1+qU_{m-1}^2)$, which is a sum of squares of degree
$4m$. So $\widetilde{\CL} -a'+\delta m^{-4}\in \mT_{\le 2k+4m}$, and since the nonnegative quartic $\widetilde{\CL} + \delta Q_{3,4}$ vanishes at $(0,0,0,0,1)\in S^4$,
\[
\err_k(\widetilde{\CL} + \delta Q_{3,4})\ge\err_{k+2m}(\widetilde{\CL})-\delta m^{-4}.
\]
Take $m=k$. For $k\geq k_0/3$, \Cref{THM:worstcaselowerbound} yields
\[
\err_k(\widetilde{\CL} + \delta Q_{3,4})\ge c(3k)^{-4}-\delta k^{-4}=\big(c\,3^{-4}-\delta\big)k^{-4}
\]
for some (independent) constant $c>0$. 
This proves the lemma with $c'=\delta_0=c\,3^{-4}/2$.
\end{proof}

Next, we have an almost-exponential upper bound on the error of the hierarchy in the generic regime, due to Bach-Rudi~\cite{BachRudi2023}. Strictly speaking, their result applies to the SOS hierarchy for trigonometric polynomials on the torus. To avoid introducing unnecessary notation here, we give the precise statement only in~\Cref{SEC:BRTransfer}.
There, we also explain how their approach can be adapted to our setting, ultimately yielding the following error bound in terms of the local condition number~$\con{F}$ defined in~\Cref{EQ:conditioning}.

\begin{restatable}[\lean]{corollary}{BRonSphere}
\label{THM:BRonSphere}
    Let $n \geq 3, d \geq 2$. For every $\eta > 1$, there are constants
    $A, C, c, \mC_0 > 0$ and $k_0 \in \N$, depending on $n, d, \eta$,
    such that, for every $F \in \mR_{n,2d}$ with $\BW{F}=1$ and
    $0 < \con{F} \leq \mC_0$, we have
    \[
        \err_k(F) \leq C \cdot (\con{F})^{-A}
        \cdot \exp \left(
            -c\big( (\con{F})^3 \cdot k\big)^{1/\eta}
        \right)
    \]
    for all $k \geq k_0$.
\end{restatable}
We refer to \Cref{SEC:BRTransfer} for the proof of \Cref{THM:BRonSphere}.
\section{Independence from the Gaussian distribution}
\label{sec:independence_general}
\subsection{Centered, non-degenerate case}
\label{sec:independence}
In this section we show the independence of  \Cref{thm:sos_error,THM:sos_error_prob_upper,THM:sos_error_prob_lower,thm:sosdeg,thm:sosdeg_prob} from the specific centered, non-degenerate probability distribution on $\mR_{n,2d}$ chosen. The proof is based on the following lemma.
\begin{lemma}
\label{lem:prob_independence}
For $i=0,1$, let $X_i \sim N(0, K_i)$ be centered non-degenerate Gaussian random variables on $\R^N$ with covariance matrices $0 \prec K_i \in \R^{N\times N}$, and denote by $\norm{\x}_{(i)} = \sqrt{\x^\top K_i^{-1} \x}$ the corresponding norms. Let $\Phi \colon \R^N \to \R_{\ge 0}$ be a positively homogeneous measurable function, i.e. such that $\Phi(r \y) = r \Phi(\y)$ for all $r > 0$ and $\y \in \R^N$. Then, for all $t > 0$,
    \[
        \frac{\lambda_{\min}(A)^{N/2}}{\sqrt{\det(A)}} \prob \left(\Phi(X_1) \ge \frac{t \norm{X_1}_{(1)}}{\sqrt{\lambda_{\min}(A)}}\right) \le \prob\left(\Phi(X_0) \ge t\norm{X_0}_{(0)}\right) \le \frac{\lambda_{\max}(A)^{N/2}}{\sqrt{\det(A)}} \prob\left(\Phi(X_1) \ge \frac{t\norm{X_1}_{(1)}}{\sqrt{\lambda_{\max}(A)}}\right)
    \]
where $A \coloneqq K_1^{-1/2} K_0 K_1^{-1/2}$ and $\lambda_{\min}(A)$ (resp. $\lambda_{\max}(A)$) denotes the smallest (resp. largest) eigenvalue of $A$. Moreover:
\[
        \frac{\lambda_{\min}(A)^{(N+1)/2}}{\sqrt{\det(A)}} \expec[\Phi(X_1)] \le \expec[\Phi(X_0)] \le \frac{\lambda_{\max}(A)^{(N+1)/2}}{\sqrt{\det(A)}} \expec[\Phi(X_1)].
\]
\end{lemma}
\begin{proof}
    Let $\lambda_{\min} = \lambda_{\min}(A)$ and $\lambda_{\max} = \lambda_{\max}(A)$. Write 
     \[
        \rho_i(\x) =  \frac{1}{(2\pi)^{N/2} \sqrt{\det(K_i)}} \exp{-\frac{1}{2} \x^\top K_i^{-1} \x} = \frac{1}{(2\pi)^{N/2} \sqrt{\det(K_i)}} \exp{-\frac{1}{2} \norm{\x}_{(i)}^2}
     \]
     for the probability density function of $X_i$. Notice that
     $\norm{\x}_{(0)}^2
=(K_1^{-1/2}x)^\top A^{-1}(K_1^{-1/2}x)$, which implies that $\norm{\x}_{(1)}/\sqrt{\lambda_{\max}} \le \norm{\x}_{(0)} \le \norm{\x}_{(1)}/\sqrt{\lambda_{\min}}$. Using this inequality and $\det(K_0) = \det(A)\det(K_1)$, we get that
    \begin{equation}
         \label{ineq:pdf}
         \frac{1}{\sqrt{\det(A)}} \rho_1(\x/\sqrt{\lambda_{\min}}) \le \rho_0(\x) \le \frac{1}{\sqrt{\det(A)}} \rho_1(\x/\sqrt{\lambda_{\max}}).
    \end{equation}
    Using inequality \eqref{ineq:pdf} and the positive homogeneity of $\Phi$, we can make a change of coordinates and get
    \begin{align*}
        \prob\left(\Phi(X_0) \ge t \norm{X_0}_{(0)}\right) & = \int_{\{ \Phi(\vb \y) \ge t \norm{\y}_{(0)} \}} \rho_0(\x) \, \dd \x \\
        & \ge \frac{1}{\sqrt{\det(A)}} \int_{\{ \Phi(\y) \ge t \norm{\y}_{(0)} \}} \rho_1(\x/\sqrt{\lambda_{\min}}) \, \dd \x \\
        & = \frac{\lambda_{\min}^{N/2}}{\sqrt{\det(A)}} \prob\left(\Phi(X_1) \ge t \norm{X_1}_{(0)}\right) \\
        & \ge \frac{\lambda_{\min}^{N/2}}{\sqrt{\det(A)}} \prob \left(\Phi(X_1) \ge \frac{t \norm{X_1}_{(1)}}{\sqrt{\lambda_{\min}(A)}}\right) 
    \end{align*}
    which concludes the proof of the lower bound of the first part. The proof of the upper bound is analogous. 
    
    The second part follows by writing $\expec[\Phi(X_i)] = \int_{\R^N} \Phi(\x) \rho_i(\x) \, \dd \x$ and using again \eqref{ineq:pdf}.
\end{proof}
    
We now apply \Cref{lem:prob_independence} to the function $\err_k$ to get the desired result.
\begin{proposition}
     \label{prop:invariance}
     If \Cref{THM:sos_error_prob_upper} holds true for one centered non-degenerate Gaussian distribution on $\mR_{n,2d}$, then the same theorem holds true for all centered non-degenerate Gaussian distributions $\prob$ on $\mR_{n,2d}$ (up to possibly changing the constants $C,c$), where in each case the norm is the one induced by the corresponding Gaussian distribution. The same holds true for \Cref{THM:sos_error_prob_lower,thm:sos_error}.
\end{proposition}
\begin{proof}
     We prove the statement for \Cref{THM:sos_error_prob_upper}, and use its conventions for the constant symbols. We also use the notation from \Cref{lem:prob_independence}. Let $F_0$ be a (nondegenerate, centered) Gaussian random polynomial in $\mR_{n,2d}$ satisfying 
     \[
        \prob\left(\err_k(F_0) > \frac{C \norm{F_0}_{(0)}}{k^M}\right) \leq \frac{c}{k^{2/3 - \e}}
\]
for all $k \geq k_0$. Notice that the function $\err_k$ is positively homogeneous. If $F_1 \in \mR_{n,2d}$ is a random polynomial with respect to another (nondegenerate, centered) Gaussian distribution, then by \Cref{lem:prob_independence} we have
\[
    \frac{\lambda_{\min}(A)^{N/2}}{\sqrt{\det(A)}} \prob \left(\err_k(F_1) > \frac{1}{\sqrt{\lambda_{\min}(A)}} \frac{C \norm{F_1}_{(1)}}{k^M}\right) \le  \prob\left(\err_k(F_0) > \frac{C\norm{F_0}_{(0)}}{k^M}\right) \leq \frac{c}{k^{2/3 - \e}} 
\]
where $A$ is as in \Cref{lem:prob_independence} and $N = \dim \mR_{n,2d}$. This concludes the proof for \Cref{THM:sos_error_prob_upper}. The proof for \Cref{THM:sos_error_prob_lower,thm:sos_error} is analogous. 
\end{proof}

We now adapt the previous results to the $\sosdeg_{2d}$ function.

\begin{proposition}
    \label{prop:invariance_bis}
    If \Cref{thm:sosdeg_prob} holds true for one centered non-degenerate Gaussian distribution on $\mR_{n,2d}$, then the same theorem holds true for all centered non-degenerate Gaussian distributions $\prob$ on $\mR_{n,2d}$ (up to possibly changing the constant $C$).
\end{proposition}
\begin{proof}
    We use the notation from \Cref{lem:prob_independence}.
    Notice that
    \begin{equation}
    \label{eq:conditional_prob}
        \prob\left( \sosdeg_{2d}(F) > 2k \mid F \in \pos_{n,2d} \right) = \frac{\prob(F \in \pos_{n,2d} \setminus \mT_{\le 2k} )}{\prob(F \in \pos_{n,2d})}.
    \end{equation}
    and that both $\mR_{n,2d} \setminus \mT_{\le 2k}$ and $\pos_{n,2d}$ are cones (i.e. sets closed under multiplication by positive scalars). For $C \subset \mR_{n,2d}$ a measurable cone, denote $\Phi_C(\y) = \norm{\y}_{(0)} \chi_{C}(\y)$, where $\chi_C$ is the indicator function. Then $\Phi_C$ is positively homogeneous by construction. By \Cref{lem:prob_independence} we get that
    \[
        \frac{\lambda_{\min}(A)^{N/2}}{\sqrt{\det(A)}} \prob \left(\Phi_C(F_1) \ge \frac{t\norm{F_1}_{(1)}}{\sqrt{\lambda_{\min}(A)}}\right) \le \prob\left(\Phi_C(F_0) \ge t \norm{F_0}_{(0)}\right) \le \frac{\lambda_{\max}(A)^{N/2}}{\sqrt{\det(A)}} \prob\left(\Phi_C(F_1) \ge \frac{t\norm{F_1}_{(1)}}{\sqrt{\lambda_{\max}(A)}}\right)
    \]
    where $F_0,F_1, A$ are as in \Cref{lem:prob_independence}. Letting $t \to 0$ this implies that
    \begin{equation}
    \label{eq:independence_prob}
        \frac{\lambda_{\min}(A)^{N/2}}{\sqrt{\det(A)}} \prob \left(F_1 \in C \right) \le \prob\left(F_0 \in C\right) \le \frac{\lambda_{\max}(A)^{N/2}}{\sqrt{\det(A)}} \prob\left(F_1 \in C\right).
    \end{equation}
    We now apply \eqref{eq:independence_prob} with $C = \pos_{n,2d} \setminus \mT_{\le 2k}$ and $C = \pos_{n,2d}$ and get
    \[
        \left( \frac{\lambda_{\min}(A)}{\lambda_{\max}(A)}\right)^{N/2}\frac{\prob(F_1 \in \pos_{n,2d} \setminus \mT_{\le 2k})}{\prob(F_1 \in \pos_{n,2d})} \le \frac{\prob(F_0 \in \pos_{n,2d} \setminus \mT_{\le 2k})}{\prob(F_0 \in \pos_{n,2d})} \le \left( \frac{\lambda_{\max}(A)}{\lambda_{\min}(A)}\right)^{N/2}\frac{\prob(F_1 \in \pos_{n,2d} \setminus \mT_{\le 2k})}{\prob(F_1 \in \pos_{n,2d})}
    \]
    which concludes the proof together with \eqref{eq:conditional_prob}.
\end{proof}
We will deduce \Cref{thm:sosdeg} directly from \Cref{thm:sosdeg_prob}. Hence also the statement of \Cref{thm:sosdeg} will be independent of the chosen probability distribution (except from the constant $C$).
\subsection{Non-centered case: smoothed analysis} \label{sec:smoothed}
In this section, we show how \Cref{thm:sos_error} can be transferred to the expected value of the error of a non-random form perturbed by a random (non-degenerate, centered) Gaussian noise. We then fix $\tilde{F} \in \mR_{n,2d}$ non-random, and assume that $F$ is a random form of the same degree and number of variables with respect to a non-degenerate centered Gaussian distribution. We are interested in bounding $\expec[\err_k(\tilde{F}+\eta F)]$, where $\eta>0$ is a fixed parameter. We will need the following notation, where $\dist$ is the distance function induced by the norm associated with $\prob$:
\begin{itemize}
    \item $\tau = \tau(\tilde{F}) \coloneqq \frac{\dist(\tilde{F}\, ,\,  \R \cdot \norm{\x}_2^{2d})}{\eta}$; and
    \item $\mM_D(t) \coloneqq \int_0^\infty r^D\rho(r-t) \, \dd r$
\end{itemize}
where $D \in \N$ and $\rho$ denotes the standard univariate Gaussian density. The notation for $\mM_D(t)$ is taken from \cite{Paine2017}, where some properties of the function $\mM_D(t)$ are listed. For instance:
\begin{itemize}
    \item $\mM_D(0)
=\frac{2^{D/2-1}}{\sqrt\pi}\Gamma\!\left(\frac{D+1}{2}\right)$;
    \item the Taylor expansion around $0$ is given by $\mM_D(t)/\mM_D(0) = \sum_j c_j t^j$, with $c_0=1$, $c_1 = \sqrt2
\frac{\Gamma((D+2)/2)}{\Gamma((D+1)/2)}$ and $c_{j+2}=\frac{D-j}{(j+1)(j+2)}c_j$ for all $j \ge 0$;
\item $\mM_D(t) \sim t^D$ as $t \to \infty$.
\end{itemize}
We are now ready to state our comparison result for the non-centered case.
\begin{proposition}
    \label{prop:smoothed}
    Fix $\eta>0$, $\tilde{F} \in \mR_{n,2d}$ non-random, and $N = \dim \mR_{n,2d}$. Assume that $F$ is a random form of the same degree and number of variables, following a non-degenerate centered Gaussian distribution with associated inner product $\langle \, \cdot \, {,}\, \cdot \, \rangle$. Using the previous notation, we have, for all $k\ge d$:
    \[
        \eta \ \frac{\mM_{N-1}(-\tau)}{\mM_{N-1}(0)} \ \expec[\, \err_k(F) \,] \le \ \expec[\, \err_k(\tilde{F} + \eta F) \,] \le \eta \ \frac{\mM_{N-1}(\tau)}{\mM_{N-1}(0)} \ \expec[\, \err_k(F) \,].
    \]
\end{proposition}
\begin{proof}
For every $F \in \mR_{n,2d}$, we can write $F = G + C \norm{\x}_2^{2d}$, where $G$ is orthogonal to $\norm{\x}_2^{2d}$ with respect to $\langle \, \cdot \, {,}\, \cdot \, \rangle$, and $C \in \R$. By definition of the SOS hierarchy we have $\err_k(F) = \err_k(G)$. The form $G$ lives in $W \coloneqq(\norm{\x}_2^{2d})^\perp$, which has dimension equal to $N-1$, and has (centered, non-degenerate) Gaussian distribution. Writing also $\tilde{F}/\eta = \tilde{G} + \tilde{C}\norm{\x}_2^{2d}$ with $\tilde{G} \in W$, we then have:
\begin{equation}
    \label{eq:1}
    \expec[\, \err_k(\tilde{F} + \eta F) \, ]= \eta \ \expec[\, \err_k(\tilde{F}/\eta +  F) \,] = \eta \ \expec[\, \err_k(\tilde{G} +  G) \,],
\end{equation}
and thus we only need to compare $\expec[\err_k(\tilde{G} +  G)]$ with $\expec[\err_k({G})]$.

By definition we have $\norm{\tilde{G}} = \tau$. Now observe that, denoting by $\rho_G$ the probability density of $G$ with respect to an orthonormal basis $\y$ of $W$:
\begin{equation}
    \label{eq:2}
    \expec[\,\err_k(\tilde{G} +  G )\,]= \int_{W} \err_k(\y) \rho_G(\y-\tilde{G}) \, \dd \y = \exp{-\tau^2/2} \expec\left[ \, \err_k(G) \exp{\langle G \, , \, \tilde{G} \rangle} \,\right]
\end{equation}
where in the last equality, we used the fact that 
\[
    \exp{-\norm{\y - \tilde{G}}^2/2}= \exp{-\tau^2/2} \exp{-\norm{\y}^2/2} \exp{\langle \y \, , \, \tilde{G} \rangle}.
\]
Since $-\tau\norm{G}\le \langle G \, , \, \tilde{G} \rangle \le \tau \norm{G}$, and using the independence of the norm $\norm{G}$ from the direction $G/\norm{G}$ and the fact that $\err_k$ is positively homogeneous, we have
\begin{equation}
    \label{eq:3}
\begin{aligned}
     \expec\left[ \, \err_k(G) \exp{\langle G \, , \, \tilde{G} \rangle} \,\right] & \le \expec[\,\norm{G} \exp{\tau \norm{G}}\ \err_k(G/\norm{G}) \,] \\ & = \frac{\expec[\,\norm{G} \exp{\tau \norm{G}}\,]}{\expec[\, \norm{G} \,]} \ \expec[\,\err_k(G) \,].
\end{aligned}
\end{equation}
Similarly we obtain the lower bound
\begin{equation}
    \label{eq:4}
\frac{\expec[\,\norm{G} \exp{-\tau \norm{G}}\,]}{\expec[\, \norm{G} \,]} \ \expec[\,\err_k(G) \,] \le \expec\left[ \, \err_k(G) \exp{\langle G \, , \, \tilde{G} \rangle} \,\right].
\end{equation}
Using a spherical change of coordinates in $W$, it is possible to show that $\expec[\norm{G}] = c \mM_{N-1}(0)$ and that $\exp{-\tau^2/2} \expec[\,\norm{G} \exp{\pm\tau \norm{G}}\,] = c \mM_{N-1}(\pm \tau)$ for some constant $c \neq 0$. Then the proposition follows by combining the equations~\Cref{eq:1,eq:2,eq:3,eq:4}.
\end{proof}

The motivation to study $\err_k(\tilde{F}+\eta F)$ probabilistically as in \Cref{prop:smoothed} is the perspective of \emph{smoothed analysis} of algorithms, see \cite{Spielman2001,Spielman2009}. Smoothed analysis studies the complexity of algorithms, by assuming that their input is a combination of a fixed deterministic input (i.e., $\tilde{F}$ in \Cref{prop:smoothed}) with random noise (i.e. $\eta F$ in \Cref{prop:smoothed}) of magnitude $\eta>0$. This study interpolates between the worst-case (for $\eta \to 0$) and the average-case (for $\eta \to \infty$), and it is a better approximation of the practical behavior of algorithms compared to the worst-case and average-case analyses. 

\Cref{prop:smoothed} says that the smoothed analysis of the SOS hierarchy is the same as the average-case one, up to an explicit constant factor depending on $\eta$ and $\tilde{F}$ and independent of $k$.

\section{Proofs of the main theorems}
\label{sec:sos_error}
In this section, we prove~\Cref{thm:sos_error,THM:sos_error_prob_upper,THM:sos_error_prob_lower,thm:sosdeg,thm:sosdeg_prob}.
Recall from \Cref{sec:independence} that bounds for general centered Gaussian distributions follow from the special case where $\prob$ is the Kostlan distribution~\eqref{EQ:Kostlan}.

\subsection{Anticoncentration for the local condition number} \label{SEC:anticoncentration}
In the proof of \Cref{THM:sos_error_prob_upper}, we need to show that $\prob(\con{F} \leq t) \leq ct^2$ for small $t$, i.e. an anticoncentration inequality for the local condition number $\con{F}$ of~\Cref{EQ:conditioning} at zero. 
In the next lemma, we establish such a result.

\begin{lemma}\label{lem:prob}
Fix $n\geq 3$ and $d\geq 2$, and let $F \in \mR_{n,d}$ be a Kostlan polynomial. Then, there is a constant~{$c > 0$}, depending only on $n, d$, such that
\[
 \prob (\con{F} \le t)\le ct^2
\]
for all $0<t< 1$.
\end{lemma}
\begin{proof}
We use the notation defined above and refer the reader e.g. to \cite{Breiding2019} for the following known facts about Kostlan forms.
For a Kostlan form $F\in \mR_{n, d}$ given as in \eqref{EQ:Kostlan} we have, at a fixed point $\y\in S^n$, $\spgrad f(\y) = \sqrt{d} \,\xi$ (where
 $\xi \sim N(0,\textrm{Id}_n)$ is the standard Gaussian vector). 
Similarly, for the spherical Hessian \eqref{eq:Hessian} at a fixed point $\y \in S^n$ we have
\begin{equation}\label{eq:Hlaw}
 H\ :=\ \Hess f(\y)\ =\ \sqrt{d(d-1)}\, W-d\, \xi_0\, \textrm{Id}_n,
\end{equation}
where $W\sim \GOE(n)$ is a Gaussian Orthogonal Ensemble (that is, $W$ is symmetric whose upper-triangular entries are independent centered Gaussian variables, diagonal entries having variance two, and off-diagonal entries having variance one; see e.g. \cite{taoTopicsRandomMatrix2012} for more information) and $\xi_0\sim N(0,1)$ is a standard Gaussian.
Moreover, $\xi$, $W$ and $\xi_0$ are all independent from each other. 
These facts follow from \eqref{EQ:Kostlan} and orthogonal invariance of the Kostlan distribution. 

Let $N_t(F)$ be the number of critical points $\x\in S^n$ of $f=F|_{S^n}$ whose spherical Hessian has smallest eigenvalue satisfying $0< \lambda_{\min} (\Hess f(\x))< t$.
Almost surely all critical points of $f$ are nondegenerate (the set of $F\in\mR_{n,d}$ for which $f$ has a
degenerate critical point is contained in a proper real algebraic subset of $\mR_{n,d}$, hence has measure
zero). Since the spherical Hessian at a local minimizer is positive semidefinite, almost surely every local
minimizer has positive definite spherical Hessian, and therefore $N_t(F)\ge1$ as long as $\con{F}<t$.
Therefore,
\[
    \prob(\,\con{F} < t \,)\ \leq\ \prob(N_t(F)\geq 1)\ \leq\ \expec [\,N_t(F)\,]
\]
where in the last step we use Markov's inequality. 
We show below that $\expec [N_t(F)]\leq ct^2$ for $0<t\leq 1$.
Since for $0<t<1$ the events $\{\con{F}<t+\varepsilon\}$ decrease to $\{\con{F}\leq t\}$, as $\varepsilon>0$ tends to zero, we have 
\begin{align}\label{eq:27}
\prob(\con{F}\leq t)=\lim_{\varepsilon\rightarrow 0^+} \prob(\con{F}<t+\varepsilon)\leq \lim_{\varepsilon\rightarrow 0^+}\expec [N_{t+\varepsilon}(F)] \leq ct^2.
\end{align}
We now give an upper bound for $\expec [N_t(F)]$.

The Kac--Rice formula \cite[(12.1.4)]{AdlerTaylor2007} applied to $N_t(F)$ gives\footnote{By $O(n+1)$-invariance,
it suffices to apply the Kac-Rice formulas (cf. \cite[Thm.~12.4.4]{AdlerTaylor2007}) on a closed spherical cap, on which there exists a smooth orthonormal frame field $E$. Slightly abusing notations, denote $f_E=(E_1F,\dots,E_nF)$, $u=\mathbf 0$, $h=\lambda_{\min}(\nabla f_E)$ and
$B=(0,t)$, where $\nabla f_E=\left( E_i E_j F\right)_{i,j=1}^n$. At zeros of $f_E$ we have $\nabla f_E=\Hess f$, see \cite[Eq.~(12.4.4)]{AdlerTaylor2007} and discussion immediately after. Technical assumptions in \cite[Thm.~12.1.1]{AdlerTaylor2007} are satisfied, since $\spgrad f(\x)$ are $\Hess f(\x)$ are independent nondegenerate Gaussian vectors at each $\x\in S^n$ and the function $\lambda_{\min}$ is Lipschitz. See \cite[Proof of Thm.~2.1]{Auffinger2012}, where the authors show that the hypotheses of \cite[Lem.~3.1]{Auffinger2012} are satisfied for the Kostlan distribution.} (cf. \cite[Lem.~3.1]{Auffinger2012})
\begin{align}
 \expec [ \, N_t(F) \, ]\ =\ \int_{S^n}\,\expec\left[ \, |\det \Hess f (\x)|\,\mathbbm{1}_{\{0< \lambda_{\min}(\Hess f (\x))< t\}}\,\Big|\, \spgrad f(\x)=\mathbf{0} \,\right]\, \rho_{\spgrad f(\x)} (\mathbf{0})\ \dd S^n(\x),
 \end{align}
where $\rho_{\spgrad f(\x)}(\mathbf{0})=(2\pi d)^{-n/2}$ is the value of the density of the Gaussian field $\spgrad f(\x)$ at $\mathbf{0}\in \R^n\simeq T_{\x} S^n$.
By the orthogonal invariance of the Kostlan distribution and the independence of $\spgrad f(\y)$ from $\Hess f (\y)$, for any fixed $\y \in S^n$ we can write
{\small \begin{equation*}
    \expec [ \, N_t(F) \, ]\ = \frac{\vol(S^n)}{(2\pi d)^{n/2}} \expec\left[ \, |\det \Hess f(\y)|\,\mathbbm{1}_{\{0< \lambda_{\min}(\Hess f(\y))< t\}}\,\Big|\, \spgrad f(\y)=\mathbf{0} \,\right] =\ \frac{\vol(S^n)}{(2\pi d)^{n/2}}\,\expec\!\left[\,\abs{\det H}\,\mathbbm{1}_{\{0< \lambda_{\min}(H)< t\}}\,\right].
\end{equation*}}
We now bound the integrand of the last expectation. Let $\lambda_1,\dots, \lambda_n$ be the eigenvalues of the $\GOE(n)$ matrix $W$. Using \eqref{eq:Hlaw}
we then have 
\[
    \abs{\det H} = \prod_{i=1}^n \vert \sqrt{d(d-1)} \lambda_i-d\,\xi_0\vert
\]and the event $0< \lambda_{\min}(H)< t$ is contained in the union of the events 
$0< \sqrt{d(d-1)}\lambda_i-d\,\xi_0 < t$, for $i=1,\dots, n$. Assume that $t \le 1$. 
On the $i$-th interval, every $j$-th factor in $\vert \det H\vert$ with $j \neq i$ satisfies 
\begin{align*}
    |\sqrt{d(d-1)}\lambda_j-d\,\xi_0|&\leq \sqrt{d(d-1)} \vert \lambda_j\vert + \vert d\, \xi_0\vert\\ &\leq  \sqrt{d(d-1)} \vert \lambda_j\vert  +  \sqrt{d(d-1)} \vert \lambda_i\vert + \vert  \sqrt{d(d-1)} \lambda_i -d \,\xi_0\vert\\ &\leq\ 2\sqrt{d(d-1)}\norm{W}_{\rm op}+t\  \\
    & \leq\ 2\sqrt{d(d-1)}\norm{W}_{\rm op} + 1.
\end{align*}
We now consider the $i$-th factor on the $i$-th interval. The density
$\rho$ of the standard Gaussian variable $\xi_0$ is bounded by $\frac{1}{\sqrt{2\pi}}$. Integrating over $\xi_0\sim N(0,1)$ gives
\[
  \int_{0<\sqrt{d(d-1)}\lambda_i-d\,z <t} (\sqrt {d(d-1)}\lambda_i-d\,z)\,\rho(z)\,\dd z
 \leq \frac{t^2}{2d\sqrt{2\pi}}.
\]
We now combine the two computations to obtain, conditioning on $W$:
\begin{align*}
    \expec\left[ \,|\det H|\,\mathbbm{1}_{\{0< \lambda_{\min}(H(W))< t\}} \mid W\, \right] & = \int_{0<\lambda_{\min}(H)< t} \prod_{j=1}^n \vert \sqrt{d(d-1)} \lambda_j (W)-d\,z\vert \rho(z)\  \dd z \\
    & \le \sum_{i =1}^n \int_{0< \sqrt{d(d-1)}\lambda_i(W)-d\,\xi_0 < t} \prod_{j=1}^n \abs{\sqrt {d(d-1)}\lambda_j(W)-d \,z} \rho(z)\ \dd z \\
    & \le \sum_{i =1}^n \frac{t^2}{2d\sqrt{2\pi}} \cdot (2\sqrt{d(d-1)} \Vert W\Vert_{\rm op}+1)^{n-1} \\
    & = \frac{n \cdot (2\sqrt{d(d-1)} \Vert W\Vert_{\rm op}+1)^{n-1}}{2d\sqrt{2\pi}} \cdot t^2.
\end{align*}
Taking expectation over $W$ concludes the proof, since the operator norm of a Gaussian matrix has finite moments of every order (this follows, e.g., by noticing that $\norm{W}_{\rm op} \le \norm{W}_{\rm Frob}$, and that the entries of such a matrix have finite moments of all orders).
\end{proof}

\begin{proposition} \label{PROP:anticoncentration}
Fix $n,d \in \N$, and let $F \in \mR_{n,d}$ be a Kostlan polynomial. Then, there is a constant~{$c > 0$}, depending only on $n, d$, such that
\[
 \prob (\con{F/\BW{F}} \le t)\le ct^2
\]
for all $0<t< 1$.
\end{proposition}

\begin{proof}
    Recall that, by definition, $\con{F/\BW{F}} = \con{F}/\BW{F}$. The direction $F/\BW{F}$ and the norm $\BW{F}$ are independent random variables, and $\prob(\BW{F} \le 1) >0$ depends only on $n$ and $d$. Hence we obtain:
    \[
        \prob (\con{F/\BW{F}} \le t) \ \prob(\BW{F} \le 1) = \prob(\con{F/\BW{F}} \le t \land \BW{F} \le 1) \le \prob(\con{F} \le t).
    \]
    Then the result follows by \Cref{lem:prob}, since $\prob(\BW{F} \le 1)>0$ depends only on $n$ and $d$.
\end{proof}

\subsection{Probabilistic upper bound for $\err_k$}\label{sec:proof_prob_upper} In this section, we complete the proof of \Cref{THM:sos_error_prob_upper}.
In~\Cref{SEC:BRTransfer}, we saw that $\err_k(F) \to 0$ almost-exponentially when $k \gg 1/(\con{F})^3$. In particular, \Cref{THM:BRonSphere} implies the following:
\begin{corollary} \label{COR:superpoly3}
    Let $n,d \in \N$ with $n \ge 3$ and $d \ge 2$. For every $M > 0$, there exist constants $C, \mC_0 > 0$, $k_0 \in \N$, depending on $M, n, d$, such that, for every $F \in \mR_{n, 2d}$ with $\BW{F}=1$ and $0 < \con{F} \leq \mC_0$,
    \[
        \err_k(F) \leq C \cdot \frac{1}{\big((\con{F})^{3} \cdot k\big)^M} \quad (\forall k \geq k_0).
    \]
\end{corollary}
\begin{proof}
    See \Cref{APP:proofs}.
\end{proof}
\begin{remark}
    \label{rem:pedantic} The restriction $\con{F} \leq \mC_0$ in \Cref{COR:superpoly3} is not essential: it can be removed by changing $C$. The proof is as follows. If $a > 1$ is big enough such that $4d^2/(a-1) \le \mathcal{C}_0$ and $F$ satisfies $\BW{F} =1$, set $b = \BW{F + \tfrac{a}{\kappa}\norm{\x}_2^{2d}}$, where $\kappa>0$ denotes the Bombieri-Weyl norm of $\norm{\x}_2^{2d}$. Using \Cref{LEM:APP_conbound}, we deduce that $\con{(F+\tfrac{a}{\kappa}\norm{\x}_2^{2d})/b} \le \mC_0$, and by positive homogeneity we have $\err_k((F+\tfrac{a}{\kappa}\norm{\x}_2^{2d})/b) = b^{-1} \err_k(F+\tfrac{a}{\kappa}\norm{\x}_2^{2d})$. We can then apply \Cref{COR:superpoly3} to $(F+a\norm{\x}_2^{2d})/b$ to conclude the proof.
\end{remark}
From~\Cref{COR:superpoly3} and \Cref{PROP:anticoncentration}, \Cref{THM:sos_error_prob_upper} follows directly.
\begin{proof}[Proof of~\Cref{THM:sos_error_prob_upper}]
Recall that by \Cref{prop:invariance} we may assume that $F$ is a Kostlan polynomial.

Fix $\e > 0$ and set $t = k^{(-1+\e)/3}$, so that $t^3 \cdot k = k^\e$. For any $K > 0$, we can use~\Cref{COR:superpoly3} (with $M = K/\e$) and \Cref{rem:pedantic} to find $C> 0$ and $k_0 \in \N$, depending only on $\epsilon, K, n$ and $d$, such that for all $F \in \mR_{n, 2d}$
\[
    t \le \con{F/\BW{F}} \implies \frac{\err_k(F)}{\BW{F}} = \err_k(F/\BW{F}) \leq C \cdot (t^{3} \cdot k)^{-K/\e} = C \cdot k^{-K}.
\]
Thus, by \Cref{PROP:anticoncentration} there exists $c > 0$ depending only on $n$ and $d$ such that
\[
    \prob \left(\err_k(F) \leq \frac{C \cdot \BW{F}}{k^{K}}\right) = \prob \left(\err_k(F/\BW{F}) \leq \frac{C}{k^{K}}\right) \geq \prob \left(\con{F/\BW{F}} \geq t\right) \geq 1 - ct^2 \geq 1 - c k^{-2/3 + 2/3\e}.
\]
Since this holds for every $K>0$, this completes the proof.
\end{proof}

\subsection{Probabilistic lower bound for $\err_k$} \label{sec:proof_prob_lower}
In this section, we prove \Cref{THM:sos_error_prob_lower}.
Before giving a proof, we discuss some auxiliary results: the first one shows that the error function is Lipschitz, and it might be of independent interest.

\begin{proposition}
    \label{prop:lip}
    Fix $n, d \in \N$, and let $\norm{ \, \cdot \,}$ be any norm on $\mR_{n,2d}$. There exists a constant $C > 0$, depending only on $n, d$ and $\norm{\,\cdot\,}$, such that, for every $k \geq d$, and $F_1, F_2 \in \mR_{n,2d}$, we have 
    \[
        |\err_k(F_1) - \err_k(F_2)| \leq C \cdot \norm{F_1 - F_2}.
    \]
    That is, $\err_k$ is $C$-Lipschitz with respect to $\norm{\,\cdot\,}$.
\end{proposition}
\begin{proof}
Consider the polynomial $Q_{n, 2d}(\x)  = (x_0^2 + \ldots + x_n^2)^d$. It is known~\cite[Prop. 5.3]{Marshall2009} that~$Q_{n,2d}$ lies in the interior of the cone $\Sigma_{2d} = \mR_{n,2d} \cap \Sigma_{\le 2d}$ of sums of squares of forms of degree $2d$. Therefore, there exists a constant $C >0$, depending only on $n, d$ and $\norm{ \, \cdot \,}$, such that, for all $F \in \mR_{n, 2d}$,
\begin{equation}
\label{eq:finite_sos}
    C \cdot \norm{F} \cdot Q_{n, 2d} \pm {F} \in \Sigma_{2d}.
\end{equation}

Since $Q_{n, 2d}(\x) = 1$ on $S^n$, this implies that
\[
C \cdot \norm{F_1 - F_2} \pm (F_1 - F_2) \in \mT_{\leq 2d} \subseteq \mT_{\leq 2k}.
\]
By the triangle inequality, it follows that $|\err_k(F_1) - \err_k(F_2)| \leq 2C \cdot \norm{F_1 - F_2}$.
\end{proof}

In this section we split the coordinates of $\R^{n+1}$, $n \ge 4$, as $(\vb{x},t,\vb{y})$, with $\vb{x}=(x_0,x_1,x_2,x_3)\in\R^4$, $t\in \R$ and $\vb{y}\in\R^{n-4}$. 
We denote by $S^4=S^n\cap \{\vb{y}=\vb{0}\}$ the $4$-dimensional sphere in the space with coordinates $(\vb{x},t)\in \R^5$.
Also, since we regard $\mR_{4,2d}$ as a subspace of $\mR_{n,2d}$ for $n\geq 4$, to distinguish between dimensions we write $\mT_{4,\le k}$ and $\mT_{n,\le k}$ to denote the truncated preorderings on $S^4$ and $S^n$ respectively.

\begin{lemma}\label{lem:restrict}
Let $F=F(\vb{x},t,\vb{y})\in \mR_{n,2d}$ with $n \ge 4$, and let $P=P(\vb{x},t)\in \mR_{4,2d}$.
Suppose that $\min_{(\vb{x},t,\vb{y})\in S^n} F(\vb{x},t,\vb{y})=\min_{(\vb{x},t)\in S^4} P(\vb{x},t)=0$ and that $P-F|_{\vb{y}=0}\in \mathcal{T}_{4,\le 2d}$.
Then $\err_k(F)\ge\err_k(P)$ for all $k\ge d$.
\end{lemma}

\begin{proof}
Let $k\geq d$. If $F-a\in \mathcal{T}_{n, \le 2k}$, restricting to $S^4$, we obtain $F|_{\vb{y}=0}-a\in \mathcal{T}_{4,\le 2k}$. Adding $P-F(\x , t, \vb 0) \in \mathcal{T}_{4,\le 2d}$ gives $P-a\in \mathcal{T}_{4,\le 2k}$.
Hence $\sos_k(F)\leq \sos_k(P)$ and so $\err_k(F)= -\sos_k(F)\ge \err_k(P) = -\sos_k(P)$.
\end{proof}

Below we denote by $\|F\|_1=\sum_{\vert \alpha\vert=2d} \vert F_\alpha\vert$ the coefficient $\ell_1$-norm of $F\in \mR_{n,2d}$ written in the basis of monomials \eqref{eq:monomial}. We now show that, translating a polynomial by a simple form multiplied by the $1$-norm, we obtain a sum of squares. Similar approaches have already been followed in the literature, see e.g. \cite[Thm.~3.3]{deKlerk2026}. In the following we use the notation $Q_{n,2j}(\x) = \norm{\x}_2^{2j}$.

\begin{lemma}\label{lem:J}
If $F=F(\x,t)\in \mR_{4,2d}$ with $d \ge 2$ is of degree at most $2d-4$ in $t$, then $\|F\|_1 Q_{3,4}Q_{4,2d-4}\pm F \in \mR_{4,2d}$ is a sum of squares.
\end{lemma}

\begin{proof}
It suffices to prove the claim for a single monomial $M$. 
Write $M=M_1M_2$ with $M_1,M_2$ monomials of degree $d$, each
of degree at most $d-2$ in $t$ and so that $\vert\deg_t(M_1)-\deg_t(M_2)\vert \leq 1$.
Note that $Q_{3,4} Q_{4,2d-4}=(x_0^2+x_1^2+x_2^2+x_3^2)^2(x_0^2+x_1^2+x_2^2+x_3^2+t^2)^{d-2}$ is a sum of squares of monomials with nonnegative integer coefficients and $M_1^2, M_2^2$ appear in $Q_{3,4} Q_{4,2d-4}$. 
Hence, $Q_{3,4} Q_{4,2d-4}-M_1^2$ and $Q_{3,4} Q_{4,2d-4}-M_2^2$ are sum of squares and so is
$Q_{3,4} Q_{4,2d-4} \pm M=\frac{1}{2}\left((Q_{3,4} Q_{4,2d-4}-M_1^2)+(Q_{3,4} Q_{4,2d-4}-M_2^2)+(M_1\pm M_2)^2\right)$.
\end{proof}

We are now ready to prove \Cref{THM:sos_error_prob_lower}.

\begin{proof}[Proof of \Cref{THM:sos_error_prob_lower}] From \Cref{prop:invariance} we can assume that $F$ is a random Kostlan polynomial.

Assume that $n\ge4$ and $2d\ge4$. 
Consider the (nonnegative) Choi-Lam quartic form $\CL \in\mR_{3,4}$ \cite{Choi1977} 
\[
    \CL(\x) \ =\ x_3^4+x_0^2x_1^2+x_1^2x_2^2+x_2^2x_0^2-4x_0x_1x_2x_3.
\]
Recall that $\CL$ is not a sum of squares but $Q_{3,2} \CL=(x_0^2+x_1^2+x_2^2+x_3^2) \CL$ is a sum of $7$ squares by \eqref{eq:Q.CL}. We regard $\CL$ as a form  $\widetilde{\CL}\in\mR_{4,4}$ in five variables, that is, $\widetilde{\CL}(\vb{x},t)=\CL(\x)$, as in \Cref{SEC:existingbounds}.
By \Cref{THM:worstcaselowerbound} and \Cref{lem:seed} there exist $k_0 \in \N$, $\delta_0\in (0,1)$ and $c' >0$ such that
$\err_k(\widetilde{\CL} + \delta Q_{3,4})\geq c' k^{-4}$ for all $k \geq k_0$ and all $\delta\in (0,\delta_0]$.
We now use $\widetilde{\CL}+\delta Q_{3,4}$ to construct a degree $2d$ form $H_0$ in $n+1$ variables such that the error function for $H_0$ and for its perturbations in some special directions has a similar behavior. Set
\begin{equation*}
H_0\ \coloneqq \ Q_{n,2d-4}\bigl(\widetilde{\CL}+\tfrac\delta2 Q_{3,4}\bigr)+Q_{n,2d-2} (Q_{n,2}-Q_{4,2}),
\end{equation*}
so that for $(\x,t,\y) \in S^n$ we have 
\begin{align*}
    H_0(\x,t,\y)& =\widetilde{\CL}(\x, t)+\tfrac\delta2 Q_{3,4}(\x)+Q_{n,2}(\x, t , \y)-Q_{4,2}(\x, t)\\ & =\CL(\x)+\tfrac\delta2 (x_0^2+x_1^2+x_2^2+x_3^2)^2+(y_0^2+y_1^2+\dots+y_{n-5}^2).
\end{align*}
We refer to \Cref{sec:lower_bound_ov} for the idea behind the construction of $H_0$.

To construct the mentioned special perturbations of $H_0$, we decompose the space of degree $2d$ forms as $\mR_{n,2d}=\mathcal{U}\oplus \mathcal{V}\oplus \mathcal{W}$,
where $\mathcal{U}=\textrm{span}_\R\{ t^{2d-\vert \alpha\vert}\x^\alpha\,:\, \vert \alpha\vert\leq 4\}$, $\mathcal{V}=\textrm{span}_\R\{t^{2d-1} y_j, t^{2d-2} x_i y_j\,:\, i=0,1,2,3,\ j=0,1,\dots n-5\}$ and $\mathcal{W}$ is the $\R$-span of all the remaining monomials.
We have $\dim\,\mathcal{U}= \dim \mR_{4,4} = 70$, $\dim\mathcal{V}=5(n-4)$ and these three subspaces are orthogonal to each other with respect to the Bombieri-Weyl inner product \eqref{eq:BW}, because monomials form an orthogonal basis.
Observe also that each monomial $M$ in $\mathcal{W}$ is of one of three kinds:
\[
    \text{(a) at least two $y_j$'s;}\qquad
    \text{(b) at least two $x_i$'s and one $y_j$;}\qquad
    \text{(c) at least five $x_i$'s and no $y_j$.}
\]
For all $(\x, t, \y) \in S^n$ these monomials $M \in \mathcal{W}$ satisfy, respectively:
\begin{enumerate}
    \item[(a)] $\abs{M(\x, t, \y)} \le \norm{\y}_2^2 = y_0^2+y_1^2+\dots+y_{n-5}^2$, since $\abs{y_i y_j} \le \max\{y_i^2,y_j^2\}$;
    \item[(b)] $\abs{M(\x, t,\y)}\le \norm{\x}_2^2 \norm{\y}_2 \le\frac12(\norm{\x}_2^4+\norm{\y}_2^2)$, since $\abs{x_i x_j} \le \max\{x_i^2,x_j^2\}$, $\abs{y_j} \le \norm{\y}_2$ and using the AM-GM inequality;
    \item[(c)] $\abs{M(\x,t,\y)}\le \norm{\x}_2^4 = (x_0^2+x_1^2+x_2^2+x_3^2)^2$, since $\vert x_i x_j x_k x_\ell\vert \leq \max\{x_i^4,x_j^4, x_k^4, x_{\ell}^4\}$.
\end{enumerate}
Hence, for all forms $W\in\mathcal{W}$ and $(\x, t, \y) \in S^n$ we have 
\begin{equation}\label{eq:abs}
\abs{W(\x, t , \y)}\le\norm{W}_1\,(\norm{\x}_2^4+\norm{\y}_2^2).
\end{equation}
The reason for the choice of $\mathcal{W}$ is that, if $W \in \mathcal{W}$ satisfies $\norm{W}_1 \le \delta/4$, then $H_0 + W$ is nonnegative on $S^n$, and its zeros are exactly the poles $(0,0,0,0,\pm 1, 0 , \dots, 0)$. Indeed, by \eqref{eq:abs} we have $H_0+W \ge \frac{\delta}{4} \norm{\x}_2^4+(1-\frac{\delta}{4})\norm{\y}_2^2$ on $S^n$, and $H_0 + W$ vanishes at the two poles.

We now claim that for all $W\in \mathcal{W}$ such that $\norm{W}_1 \leq \delta/4$ as above, we have $\err_k(H_0+W)\ge c' k^{-4}$ for all $k\geq \max\{k_0,d\}$.
Indeed, for $(\x, t, \vb 0) \in S^4 \subset S^n$, we have
\begin{align*}
    (Q_{4,2d-4}&(\widetilde{\CL}+\delta Q_{3,4}))(\x, t) -(H_0+W)(\x, t, \vb 0) = \tfrac\delta2 (Q_{4,2d-4} Q_{3,4})(\x,t)-W(\x, t, \vb 0) \\ & = (\tfrac\delta2 -\norm{W(\x, t,\vb 0)}_1) (Q_{4,2d-4}Q_{3,4})(\x,t) + \norm{W(\x, t,\vb 0)}_1 (Q_{4,2d-4}Q_{3,4})(\x,t) - W(\x, t, 0)
\end{align*}
which is a sum of squares by \Cref{lem:J} (the hypotheses are satisfied since $W(\x , t, \vb 0)$ consists of monomials of kind (c) and $\norm{ W(\x , t, \vb 0)}_1\leq \delta/4$).
Since this expression is a sum of squares, we apply \Cref{lem:restrict} to $H_0+W$ and $Q_{4,2d-4}(\widetilde{\CL}+\delta Q_{3,4})$ (both forms having $0$ as the minimal value on the sphere) to conclude that \[
\err_k(H_0+W)\geq \err_k(Q_{4,2d-4}(\widetilde{\CL}+\delta Q_{3,4})) =  \err_k(\widetilde{\CL}+\delta Q_{3,4})\geq c'k^{-4}
\]for all $k\geq \max\{k_0,d\}$.

\medskip

We have just shown that forms $F$ in the ball $\{H_0+W  \mid W\in \mathcal{W},\norm{W}_1\leq \delta/4\}$, in the affine space $H_0+\mathcal{W}$ of codimension $70+5(n-4)$, satisfy $\err_k(F)\geq c' k^{-4}$ for all large enough $k$.
Orthogonal changes of variables preserve the error function, and thus $\err_k(F\circ g)=\err_k(F)\geq c' k^{-4}$ for all $g\in O(n+1)$.
Let us consider rotations $g_{ij}=g_{ij}(\theta_{ij})$, (respectively, $g_{4j}=g_{4j}(\theta_{4j})$) in the coordinate plane of $x_i$, $i=0,1,2,3$, (respectively, of $t$ for $i=4$) and $y_j$, $j=0,1,\dots, n-5$. 
Orthogonal transformations $g(\Theta) := \prod_{i=0}^4 \prod_{j=0}^{n-5} g_{ij}(\theta_{ij})$ constitute, locally near the identity $\textrm{Id}=g(\boldsymbol{0})\in O(n+1)$, a submanifold of $O(n+1)$ of dimension $5(n-4)$ and which is transversal to the stabilizer of the coordinate space $(\x,t, \vb 0) \cong \R^5 \subset \R^{n+1}$.
Consider the map
\[\Phi: \mathcal{U}\times \R^{5(n-4)}\times \mathcal{W}\rightarrow \mR_{n,2d}, \quad\Phi(U,\Theta,W)=(H_0+W)\circ g(\Theta)+U.\]
Observe that $\Phi$ has invertible differential at $(\mathbf{0},\mathbf{0},\mathbf{0})\in \mathcal{U}\times \R^{5(n-4)}\times \mathcal{W}$.
Indeed, the derivative of $\Phi$ at $(\mathbf{0},\mathbf{0},\mathbf{0})$ in the direction of any $(U,\mathbf{0},W)$ equals $U+W$, as $\Phi(U,\mathbf{0},W) = (H_0+W)\circ g(\mathbf{0})+U = H_0+U+W$.
By the $O(n+1)$-invariance of $Q_{n,2d-4}$ and $Q_{n,2d-2}$, the derivative of $H_0\circ g_{ij}(\theta_{ij})$ at $\theta_{ij}=0$ is equal to
\[
2Q_{n,2d-2}x_iy_j-Q_{n,2d-4}y_j\,\partial_{x_i}\bigl(\widetilde{\CL}+\tfrac\delta2 Q_{3,4}\bigr)\quad \textrm{for}\quad i=0,1,2,3,\quad \textrm{and}\quad 
2Q_{n,2d-2}ty_j\quad \textrm{for}\quad i=4.
\]
Its component in $\mathcal{V}$ is $2t^{2d-2}x_iy_j$ and $2t^{2d-1}y_j$ respectively.
So, with respect to the monomial basis, the Jacobian matrix of $\Phi$ at $(\mathbf{0},\mathbf{0},\mathbf{0})$ is block triangular with invertible diagonal blocks (the block corresponding to derivatives in the direction of $\mathcal{U}$ and $\mathcal{W}$ being the identity).

By the inverse function theorem, for all sufficiently small $\eta>0$ and $r\in (0, \delta/4]$ the box $B_{r,\eta}:=\{(U,\mathbf{\Theta},W)\,|\, \BW{U}<\eta, \norm{\mathbf{\Theta}}_2 <r, \norm{W}_1< r\}$ is mapped diffeomorphically under $\Phi$ to an open neighborhood of $H_0=\Phi(\mathbf{0},\mathbf{0},\mathbf{0})\in \mR_{n,2d}$.
By the discussion above and \Cref{prop:lip} (which shows that the error function is Lipschitz), for any $F=(H_0+W)\circ g(\mathbf{\Theta})+U$ in $\Phi(B_{r,\eta})$ we have
\begin{align}
    \err_k((H_0+W)\circ g(\mathbf{\Theta})+U) \geq \err_k((H_0+W)\circ g(\mathbf{\Theta})) - C\BW{U}\ >\ \frac{c'}{k^4} - C\eta,
\end{align}
where $C>0$ is the Lipschitz constant of the function $\err_k$.
Taking $\eta=c' k^{-4}/(2C)$ we obtain for all large enough $k$ a uniform estimate $\err_k(F)\geq c' k^{-4}/2$ for all $F\in \Phi(B_{r,\eta})$.
To complete the proof it remains to estimate the Gaussian probability of $\Phi(B_{r,\eta})$.
For this, let $\rho$ be the density of the Kostlan distribution.
Applying the change of variables formula, we can write the Gaussian probability of $\Phi(B_{r,\eta})$ as
\begin{align}
    \prob(F\in \Phi(B_{r,\eta}))\ =\ \int_{\Phi(B_{r,\eta})} \rho(F)\, \dd F\ =\ \int_{B_{r,\eta}} \rho(\Phi(U,\mathbf{\Theta},W)) \abs{\det J\Phi(U,\mathbf{\Theta},W)}\, \dd U \dd\mathbf{\Theta} \dd W.
\end{align}
Over the bounded set $\Phi(B_{r,\eta})$ the density $\rho$ is bounded from below by a constant $a>0$.
For sufficiently small $r>0$ and $\eta$ the Jacobian is bounded as $\abs{\det J\Phi(U,\mathbf{\Theta},W)} \geq \frac{1}{2} \abs{\det J\Phi(\mathbf{0},\mathbf{0},\mathbf{0})}>0$.
As the volume of the box $B_{r,\eta}$ equals $V \eta^{70}$ for some constant $V>0$ depending on $r, d$ and $n$ only, we obtain
\begin{align}
    \label{ineq:no_norm}
     \prob(\err_k(F) \ge c'/(2k^4)) \ge \prob(F\in \Phi(B_{r,\eta}))\ \geq\ \frac{a}{2} \vert\det J\Phi(\mathbf{0},\mathbf{0},\mathbf{0})\vert V \eta^{70}\ \geq\ c'' k^{-4\cdot 70}
\end{align}
for all large $k$, with the above choice of $\eta = c' k^{-4}/(2C)$ and some constant $c''>0$. Finally, assuming $\eta \le 1$, for every $F \in \Phi(B_{r,\eta})$ we have 
\[
    \BW{F} \le \BW{(H_0 + W) \circ g(\Theta)} + \BW{U} \le \BW{H_0} + \BW{W} + 1 \le \BW{H_0} + r +1 \eqqcolon M
\]
where we used the orthogonal invariance of the Bombieri-Weyl norm and the inequality $\BW{W} \le \norm{W}_1$.
Hence $c'/(2k^4) \ge (c'\BW{F})/(2Mk^4)$, which implies, together with \eqref{ineq:no_norm}:
\[
    \prob(\err_k(F) \ge \frac{c'\BW{F}}{2Mk^4}) \ge \frac{c''}{k^{4\cdot 70}}. \qedhere
\]
\end{proof}

\subsection{From probabilities to expectation} \label{sec:proof_expec_sos_error} We now deduce \Cref{thm:sos_error} from \Cref{THM:sos_error_prob_upper,THM:sos_error_prob_lower}.
\begin{proof}[Proof of \Cref{thm:sos_error}] We start by proving the upper bound. Recall that $F/\norm{F}$ and $\norm{F}$ are independent random variables, so that $\expec[\err_k(F)] = \expec[\norm{F}] \expec[\err_k(F/\norm{F})]$, where $0<\expec[\norm{F}]<\infty$ is a constant depending on $n, d$ and $\norm{\, \cdot \,}$. Using \Cref{THM:sos_error_prob_upper,THM:worstcase}, and the positive homogeneity of the error function, for all $M, k \gg 0$ and $\epsilon$ sufficiently small:
    \begin{align*}
        \expec \big[ \, \err_k(F/\norm{F}) \, \big]  = & \  \expec \left[ \, \err_k(F/\norm{F}) \ \mid \ \err_k(F/\norm{F}) < \frac{C}{k^M} \, \right] \prob\left(\err_k(F/\norm{F}) < \frac{C}{k^M} \right) + \\ & \quad+ \expec \left[ \, \err_k(F/\norm{F}) \ \big| \ \err_k(F/\norm{F}) > \frac{C}{k^M} \, \right] \prob\left(\err_k(F) > \frac{C\norm{F}}{k^M} \right) \\
        \le & \ \frac{C_1}{k^M} \cdot 1 + \frac{C_2}{k^4} \cdot \frac{C_3}{k^{2/3-\epsilon}} = O\left(\frac{1}{k^{14/3-\epsilon}}\right)
    \end{align*}
    concluding the proof of the upper bound. For the lower bound, we use \Cref{THM:sos_error_prob_lower} to obtain:
    \begin{align*}
        \expec \big[ \, \err_k(F/\norm{F}) \, \big]  & \ge \expec \left[ \, \err_k(F/\norm{F}) \ \big| \ \err_k(F/\norm{F}) > \frac{C}{k^4} \, \right] \prob\left(\err_k(F) > \frac{C\norm{F}}{k^4} \right) \\  &\ge \frac{C_2}{k^4}  \cdot \frac{C_4}{k^{4\cdot 70}} = \Omega\left( \frac{1}{k^{4+4\cdot 70}} \right)
    \end{align*}
    concluding the proof.
\end{proof}
\subsection{Average-case SOS representations: proofs of \Cref{thm:sosdeg,thm:sosdeg_prob}}
\label{sec:sosdeg_error}

We can deduce \Cref{thm:sosdeg_prob} from \Cref{thm:sos_error} using the following lemma.
\begin{lemma}
    \label{lem:prob_sosdeg_upper}
    Let $\prob$ be a centered non-degenerate Gaussian probability distribution on $\mR_{n,2d}$. Then there exists $C > 0$ depending on $n$, $d$ and $\prob$ such that for all $k \ge d$, we have  
    \[
        \prob(\sosdeg_{2d}(F) > 2k \mid F \in \pos_{n,2d}) \le C \expec[\err_k(F)].
    \]
\end{lemma}
\begin{proof}
    As in \Cref{sec:random_model},
    write a random Gaussian form $F \in \mR_{n,2d}$ as $F = G + \xi\tfrac{\norm{\vb x}_2^{2d}}{\kappa}$ for $\xi \sim N(0,1)$, $\kappa > 0$ equal to the norm of $\norm{\vb x}_2^{2d}$, and $G$ orthogonal to $\norm{\vb x}_2^{2d}$ with respect to the inner product inducing $\prob$ (the two random variables $G\in (\norm{\x}_2^{2d})^\perp$ and $\xi$ are independent).
    Write
        \begin{equation*}
        \prob\left( \sosdeg_{2d}(F) > 2k \mid F \in \pos_{n,2d} \right) = \frac{\prob(F \in \pos_{n,2d} \setminus \mT_{\le 2k} )}{\prob(F \in \pos_{n,2d})}.
    \end{equation*}
    as in \eqref{eq:conditional_prob}, and
    notice that $F_{\min} = G_{\min} + \xi/\kappa$ and that $\sos_k(F) = \sos_k(G)+\xi/\kappa$. Therefore, writing $\rho$ for the probability density of $\xi$:
    \begin{align*}
        \prob(F \in \pos_{n,2d} \setminus \mT_{\le 2k} ) & = \prob(F_{\min} > 0 > \sos_k(F)) \\ 
        & = \prob(-\kappa G_{\min} < \xi < -\kappa \sos_k(G)) \\
        & = \expec_{G\in (\norm{\x}_2^{2d})^\perp}\left[ \, \prob(-\kappa G_{\min} < \xi < -\kappa \sos_k(G) \mid G) \, \right] \\
        & = \expec_{G\in (\norm{\x}_2^{2d})^\perp}\left[ \, \int_{-\kappa G_{\min}}^{-\kappa \sos_k(G)} \rho(z) \, \dd z \, \right] \\
        & \le \frac{\kappa}{\sqrt{2\pi}} \expec_{G\in (\norm{\x}_2^{2d})^\perp}\left[ \, G_{\min} - \sos_k(G) \, \right] \\
        & = \frac{\kappa}{\sqrt{2\pi}} \expec\left[ \, \err_k(F) \, \right].
    \end{align*}
    Dividing by $\prob(F \in \pos_{n,2d})$ concludes the proof.
\end{proof}

\begin{proof}[Proof of \Cref{thm:sosdeg_prob}]
    Combine \Cref{thm:sos_error} and \Cref{lem:prob_sosdeg_upper} to obtain the proof.
\end{proof}

We can now deduce \Cref{thm:sosdeg} from \Cref{thm:sosdeg_prob}.

\begin{proof}[Proof of \Cref{thm:sosdeg}]
    Using \Cref{thm:sosdeg_prob} we get that, for $t \ge 2k_0$:
    \[
        \prob(\sosdeg_{2d}(F) > t \mid F \in \pos_{n,2d}) \le \min \left\{\, 1 , \frac{4^\ell C}{t^\ell} \right\}.
    \]
    Hence, for $0<m<\ell$ we obtain:
    \begingroup
    \allowdisplaybreaks
    \begin{align*}
        \expec[\sosdeg_{2d}(F)^m \mid F \in \pos_{n,2d}] & = \int_{0}^\infty \prob(\sosdeg_{2d}(F)^m > t \mid F \in \pos_{n,2d}) \, \dd t \\
        & = m\int_{0}^\infty t^{m-1}\prob(\sosdeg_{2d}(F) > t \mid F \in \pos_{n,2d}) \, \dd t \\
        & \le (2 k_0)^{m} + m\int_{0}^\infty t^{m-1}\min \left\{1, \frac{4^\ell C}{t^
        {\ell}} \right\} \dd t \\
        & = (2 k_0)^{m} + m \left(\int_0^{4C^{1/\ell}} t^{m-1}\dd t + \int_{4C^{1/\ell}}^\infty t^{m-1} \cdot \frac{4^\ell C}{t^
        {\ell}} \, \dd t \right)   \\
        & = (2 k_0)^{m} + 4^m \cdot C^{m/\ell} \cdot \frac{\ell}{\ell - m} < \infty. \qedhere
    \end{align*}
    \endgroup
\end{proof}

\appendix
\crefalias{section}{appendix}
\crefalias{Section}{Appendix}
\renewcommand{\theHsection}{\Alph{section}}
\renewcommand{\theHtheorem}{\theHsection.\arabic{theorem}}
\renewcommand{\theHlemma}{\theHsection.\arabic{lemma}}
\renewcommand{\theHcorollary}{\theHsection.\arabic{corollary}}
\renewcommand{\theHproposition}{\theHsection.\arabic{proposition}}
\section{Almost-exponential error bounds on the sphere under local conditioning}
\label{SEC:BRTransfer}

In this section, we show how to adapt an almost-exponential error bound for the trigonometric SOS hierarchy due to Bach-Rudi~\cite{BachRudi2023}, so that
\begin{enumerate}
    \item it applies to the SOS hierarchy over the sphere; and
    \item it applies using our local condition number $\con{F}$ defined in~\eqref{EQ:conditioning}.    
\end{enumerate}
The former relies on a purely technical construction (presented in \Cref{SEC:BRreduction}), which extends a correspondence between trigonometric SOS and the preordering of the hypercube that was already noted in~\cite{BachRudi2023}. The latter requires only minor modifications to the techniques of~\cite{BachRudi2023}, which we outline in~\Cref{SEC:BRlocal}.

\subsection{Trigonometric sums of squares} We recall the necessary notation to state the main result from \cite{BachRudi2023}.
An $(n+1)$-variate \emph{trigonometric polynomial} of degree~${d \in \N}$ is a $1$-periodic function of the form
\[
G(\theta_0,\ldots,\theta_n)
=
Q(\cos2\pi\theta_0,\sin2\pi\theta_0,\ldots,\cos2\pi\theta_n,\sin2\pi\theta_n), \quad \theta \in [0,1]^{n+1},
\]
where $Q\in\mathbb R[u_0,v_0,\ldots,u_n,v_n]$ is an ordinary polynomial
with combined degree at most $d$ in each pair $(u_i,v_i)$, $0 \leq i \leq n$ (thus of total degree at most $(n+1)d$). Equivalently, $G$ is of the form
\[
    G(\theta) = \sum_{\|\omega\|_\infty \leq d} \widehat{G}(\omega) \cdot \exp(2i\pi \omega^\top \theta), \quad \theta \in [0,1]^{n+1},
\]
where the Fourier coefficients $\widehat{G}(\omega) \in \mathbb{C}$ satisfy $\widehat{G}(\omega)^* = \widehat{G}(-\omega)$, and $\omega\in \Z^{n+1}$.
We write $\mG_{n, d}$ for the set of all such functions. We equip $\mG_{n,d}$ with the $\mathcal{F}$-norm $\|G\|_\mathcal{F} \coloneqq \sum_{\omega} |\widehat{G}(\omega)|$.
For $k \in \N$, we write
\[
\Sigma^{\rm trig}_{\leq k} \coloneqq \Big\{ \sum_{j=1}^m G_j^2 \colon m \in \N, \ G_j \in \trig_{n,\lfloor k/2 \rfloor} \Big\}
\]
for the convex cone of trigonometric sums of squares of degree $k$. In analogy with \Cref{sec:notations}, we can then define, for any $G \in \trig_{n, 2d}$,
\[
    \sos_k^{\rm trig}(G) := \sup \{ \, \lambda \in \R \mid G - \lambda \in \Sigma^{\rm trig}_{\leq k} \, \} \quad \text{and} \quad \err_k^{\rm trig}(G) := G_{\min} - \sos_k^{\rm trig}(G)
\]
where $G_{\min} \coloneqq \min_{\theta \in [0,1]^{n+1}} G(\theta)$. We refer to $(\sos_k^{\rm trig}(\cdot))_{k \in \N}$ as the trigonometric SOS hierarchy.

Using a condition number $\conBR{G} \geq 0$ defined below in~\eqref{EQ:BRcon}, one can show the following.
\begin{theorem}[\cite{BachRudi2023}] \label{THM:BRmain} Let $n, d \in \N$. 
For every $\eta > 1$, there are constants $A, C, c, \mC_0 > 0$ and $k_0 \in \N$, depending on $n, d, \eta$, such that, for every $G \in \trig_{n, 2d}$ with $\norm{G}_{\mathcal{F}} =1$ and $0 < \conBR{G} \leq \mC_0$, we have\footnote{In~\cite[Thm. 4.1]{BachRudi2023}, this bound is mistakenly stated with exponent $\eta > 1$ rather than $1/\eta < 1$. We also remark that in our formulation of the theorem we allow multiple global minimizers, while Bach-Rudi assume that the global minimizer is unique. However, it is already noted in \cite{BachRudi2023} that their result extends to this more general setting.}
\[
\err_k^{\rm trig}(G) \leq C \cdot (\conBR{G})^{-A} \cdot \exp \left( -c( \conBR{G} \cdot k)^{1/\eta} \right)
\]
for all $k \geq k_0$.
\end{theorem}
The goal of this appendix is to derive the following variant of~\Cref{THM:BRmain}. 
\BRonSphere*

\subsection{Reduction to trigonometric SOS}
\label{SEC:BRreduction}
First, we show how to reduce from homogeneous polynomials over the sphere to trigonometric polynomials. Let $0\neq F \in \mR_{n,2d}$, with $d \ge 2$. Consider the polynomial~$P_F \in \R[\x]_{\leq 2d}$ in~${n+1}$ variables $\x = (x_0, \ldots, x_n)$ given by
\begin{equation}
    \label{EQ:P_F}
    P_F(\x) \coloneqq F(2\x) - F_{\min} \cdot \|2\x\|_2^{2d} + \BW{F} \cdot 2d (\|2\x\|_2^2 - 1)^2.
\end{equation}
The point of this construction is that $P_F(\x/2) = F(\x) - F_{\min}$ for $\x \in S^n$, and that the local (resp. global) minimizers of $F$ on $S^n$ correspond one-to-one with local (resp. global) minimizers of $P_F$ on $\R^{n+1}$:
\begin{enumerate}
    \item if $\x^*$ is a global minimizer of $F$ on $S^n$, then $\x^*/2$ is a global minimizer of $P_F$ with $P_F(\x^*/2) =0$;
    \item if $\x^*$ is a local minimizer of $F$ on $S^n$, then $\x^*/\rho$ is a local minimizer of $P_F$ for some $\rho \geq 2$;
    \item if $\x^*$ is a local minimizer of $F$ on $S^n$ with positive definite \emph{spherical} Hessian, then the corresponding local minimizer of $P_F$ has positive definite (ordinary) Hessian, and we can control the eigenvalues.
\end{enumerate}
The local (and hence global) minimizers of $P_F$ thus lie within a ball of radius $1/2$ around the origin. In particular, they lie within the interior of the hypercube $[-1, 1]^{n+1}$.

Consider also the trigonometric polynomial 
\begin{equation}
\label{EQ:trigono}
    G_F(\theta) \coloneqq P_F(\cos 2\pi\theta_0, \ldots,  \cos 2\pi\theta_n), \quad \theta \in [0,1]^{n+1}.
\end{equation}
The following lemmas show that $G_F$ preserves the invariants $\BW{F}$ and $\con{F}$ in a natural way, and that the error of the SOS hierarchy for $F$ at level $(n+1) \cdot k$ is bounded by the error of the trigonometric SOS hierarchy for $G_F$ at level $k$. Together, they allow us to carry over results on trigonometric SOS to the sphere.
\begin{lemma} \label{LEM:preserveconditioning}
Let $F \in \mR_{n,2d}$ and let $G_F \in \trig_{n, 2d}$ be as in~\eqref{EQ:trigono}.
Then, we have 
\begin{enumerate}[itemsep=0.1cm]
    \item $\|G_F\|_{\mathcal{F}} \leq 2(4^d(n+1)^d+16d(n+1)^2) \cdot \BW{F}$,
    \item $\lambda_{\min} \left( \nabla^2G_F(\theta) \right) \geq 24\pi^2/2^d \cdot \con{F}$ whenever $\theta \in [0,1]^{n+1}$ is a local minimizer of $G_F$.
\end{enumerate}
\end{lemma}
\begin{proof}
    See~\Cref{APP:proofs}.
\end{proof}

\begin{lemma} \label{LEM:SOStransfer}
Let $F \in \mR_{n,2d}$ and let $G_F \in \trig_{n, 2d}$ be as in~\eqref{EQ:trigono}.
Then, we have
\[
\err_{(n+1)k}(F) \leq \err_k^{\rm trig}(G_F)
\]
for all $k \ge 2d$.
\end{lemma}
\begin{proof}
Let $k \in \N$, and let $\e > 0$. Suppose that $\err_k^{\rm trig}(G_F) \leq \e$. As $\min_{\theta \in [0,1]^{n+1}}G_F(\theta) = 0$, this means that $G_F + \e \in \Sigma^{\rm trig}_{\leq k}$. Bach-Rudi~\cite[\S 2.2]{BachRudi2023} already show that this implies that $P_F + \e$ lies in the preordering generated by $1-x_0^2, \ldots, 1-x_n^2$ at degree $(n+1)k$. That is,
\[
P_F(\x) + \e
=
\sum_{I \subseteq \{0, \ldots, n\} }\sigma_{I}(\x) \cdot \prod_{i\in I}(1-x_i^2),
\]
where each $\sigma_I$ is a sum of squares with $\mathrm{deg}(\sigma_I) + 2|I| \leq (n+1)k$. After substituting $\x$ with $\x/2$, each generator $1-x_i^2$ lies in the preordering~\eqref{EQ:preord} of the sphere; namely
\[
    1 - \left(\frac{x_i}{2}\right)^2 = \frac{3}{4} + \sum_{j \neq i} \left( \frac{x_j}{2} \right)^2 + \frac{1}{4} (1-\norm{\x}_2^2) \in \mT_{\leq 2}.
\]
Thus, $P_F(\x/2) + \epsilon$ lies in $\mT_{\leq (n+1)k}$. Using the equivalent definition~\eqref{EQ:preord_equiv}, there exists $\sigma \in \Sigma_{\leq (n+1)k}$ so that 
\[
F(\x) - (F_{\min} - \e)\norm{\x}^{2d} = P_F(\x/2) + \e = \sigma(\x) \quad \forall \x \in S^n.
\]
We conclude that $F(\x) - (F_{\min} - \e)\norm{\x}_2^{2d} \in \mT_{\leq (n+1)k}$, i.e. that $\err_{(n+1)k}(F) \leq \e$.
\end{proof}

\subsection{Bach-Rudi with local conditioning} 
\label{SEC:BRlocal} Here, we show how to modify the proof of~\Cref{THM:BRmain} in~\cite{BachRudi2023} to obtain almost-exponential convergence under a
local condition number for trigonometric polynomials analogous to the one we defined for homogeneous polynomials on $S^n$ in~\Cref{EQ:conditioning}. See~\Cref{COR:BRlocal} below for the precise statement. Together with~\Cref{LEM:preserveconditioning} and~\Cref{LEM:SOStransfer}, this yields~\Cref{THM:BRonSphere}.

Let $G \in \trig_{n, 2d}$. Write $G^{\rm gbl}_\star \subseteq [0,1]^{n+1}$ for the set of global minimizers of $G$, and $\dist_\infty(\theta, G^{\rm gbl}_\star)$ for the distance of $\theta$ from the set of points $G^{\rm gbl}_\star$ inside the torus $[0,1]^{n+1}/\sim$, using the quotient metric induced by the $\infty$-norm in the coefficients. Then, the invariant $\conBR{G}$ of~\Cref{THM:BRmain} is defined by Bach-Rudi in~\cite{BachRudi2023} as
\begin{alignat}{2}
    \conBR{G}
    \coloneqq
    \label{EQ:BRcon}
    &\max_{\lambda,\alpha,\beta}
    \min\{\lambda,\beta,\alpha\},
    &&\qquad \text{where $\lambda, \beta >0$ and $0<\alpha<1/2$ are s.t.} \\
    \notag    &\lambda_{\min}\!\bigl(\nabla^2 G(\theta)\bigr)
    \ge \lambda
    &&\qquad \text{whenever }
    \dist_\infty(\theta,G^{\rm gbl}_\star)\le \alpha,
    \\
    \notag
    &G(\theta)-G_{\min}
    \ge \beta
    &&\qquad \text{whenever }
    \dist_\infty(\theta,G^{\rm gbl}_\star)\ge \frac{\alpha}{2}.
\end{alignat}

In their proof of~\Cref{THM:BRmain}, Bach-Rudi decompose $G - G_{\min}$ as a sum-of-squares of smooth functions with bounded (higher-order) derivatives. They then truncate the Fourier series of these functions to obtain an approximation of $G - G_{\min}$ by a sum-of-squares of trigonometric polynomials of bounded degree. 
The core idea of their construction is to provide a separate decomposition around each zero of $G - G_{\min}$ (i.e., around each global minimizer of $G$), and away from those zeros, where $G - G_{\min}$ is strictly positive.
Then, they glue these decompositions together using a smooth partition of unity, see~\cite[\S4.1]{BachRudi2023}.

Away from global minimizers, $G - G_{\min} \geq \beta > 0$ is strictly positive, which means $\sqrt{G - G_{\min}}$ is smooth with bounded derivatives.
There, we can simply write $G - G_{\min} = \big(\sqrt{G - G_{\min}}\big)^2$. Around a global minimizer~$\theta^*$, this trick does not work ($\sqrt{G - G_{\min}}$ is not even differentiable at $\theta^*$). 
Instead, Bach-Rudi use a Taylor expansion at $\theta^*$ to write
\begin{align*}
    G(\theta) - G_{\min} &= \underbrace{G(\theta^*) - G_{\min}}_{=0} +  \underbrace{\nabla G(\theta^*) \cdot (\theta - \theta^*)}_{=0}+  (\theta - \theta^*)^\top R(\theta) \cdot (\theta - \theta^*)
\\
&= \sum_{i=1}^{n+1} \left((\theta - \theta^*)^\top R(\theta)^{1/2} \cdot z_i \right)^2,
\end{align*}
where $R(\theta) = \int_{0}^1(1-t)\nabla^2 G(\theta^* + t(\theta-\theta^*))\, \dd t$ is the integral remainder, $R(\theta)^{1/2}$ is its matrix square root, and $\{z_1, \ldots, z_{n+1}\}$ is an arbitrary orthonormal basis of $\R^{n+1}$.
For each $\theta$ with $\|\theta - \theta^*\|_\infty \le \alpha$, we have $\nabla^2 G(\theta) \succeq \conBR{G} \cdot \mathrm{Id}_{n+1}$ by assumption, which implies that $R(\theta) \succeq (\conBR{G}/2) \cdot \mathrm{Id}_{n+1}$. This can be used to show an upper bound on the derivatives of each of the functions $\theta \mapsto (\theta - \theta^*)^\top R(\theta)^{1/2} \cdot z_i$ around $\theta^*$.

For us, the upshot is that the construction of Bach-Rudi goes through if one instead provides a separate decomposition around each \emph{local} minimizer. Indeed, for a local minimizer~$\theta^*$, we get
\[
G(\theta) - G_{\min} =  \underbrace{G(\theta^*) - G_{\min}}_{\ge 0} + \sum_{i=1}^{n+1} \left((\theta - \theta^*)^\top R(\theta)^{1/2} \cdot z_i \right)^2.
\]
The nonnegative constant $G(\theta^*) - G_{\min}$ can obviously be written as a square, and its derivatives are all zero. 
Thus, writing $G^{\rm loc}_\star$ for the set of local minimizers of $G$ on $[0,1]^{n+1}$, one can prove an analog of~\Cref{THM:BRmain} using the modified invariant\footnote{Similarly to before, any $G \in \trig_{n,2d}$ with $\overline{\conBR{G}} > 0$ has a finite number of (isolated) local minimizers, and the total number of local minimizers can be bounded uniformly in $n, d$.}
\begin{alignat*}{2}
\overline{\conBR{G}}
    \coloneqq
    \label{EQ:BRconmod}
    &\max_{\lambda,\alpha,\beta}
    \min\{\lambda,\beta,\alpha\},
    &&\qquad \text{where $\lambda, \beta, \alpha$ are s.t.} \\
    &\lambda_{\min}\!\bigl(\nabla^2 G(\theta)\bigr)
    \ge \lambda
    &&\qquad \text{whenever }
    \dist_\infty(\theta,G^{\rm loc}_\star)\le \alpha,
    \\
    &G(\theta)-G_{\min}
    \ge \beta
    &&\qquad \text{whenever }
    \dist_\infty(\theta,G^{\rm loc}_\star)\ge \frac{\alpha}{2}.
\end{alignat*}
As we show now, the advantage of~$\overline{\conBR{G}}$ over $\conBR{G}$ is that it can be bounded solely in terms of the parameter
\begin{equation}
    \con{G} := \min_{\theta \in [0,1]^{n+1}} \left\{\lambda_{\min} \left( \nabla^2G(\theta)\right) : \theta \text{ is a local minimizer of $G$} \right\},
\end{equation}
which is the natural counterpart to our local condition number $\con{F}$ on the sphere defined in~\eqref{EQ:conditioning}.

\begin{proposition} \label{PROP:conditioningsimplified}
    Let $n,d \in \N$, and let $t >0$. Then, there exists a constant $c > 0$, depending only on $n, d$, such that, for every $G \in \trig_{n, 2d}$ with $\|G\|_{\mathcal{F}} \leq 1$ and $\con{G} \geq t$, we have
\begin{alignat}{2}
\label{EQ:conditiontransfer1}
\lambda_{\min}\!\bigl(\nabla^2 G(\theta)\bigr)
    &\geq t/2
    &&\qquad \text{whenever }
    \dist_\infty(\theta, G_\star^{\rm loc}) \leq c \cdot t,
    \\
\label{EQ:conditiontransfer2}
    G(\theta)-G_{\min}
    &\ge (c^2/16) \cdot t^3
    &&\qquad \text{whenever }   \dist_\infty(\theta,G_\star^{\rm loc}) \ge (c/2) \cdot t.
\end{alignat}
In other words, there exists a constant $C > 0$ depending only on $n, d$ such that
\[    \overline{\conBR{G}} \ge C\cdot \big(\con{G}\big)^3.
\]
\end{proposition}
\begin{proof}
By equivalence of norms on the finite-dimensional vector space $\trig_{n, 2d}$, there is a constant $L > 0$, depending only on $n, d$, such that $\nabla^2G$ is $L$-Lipschitz with respect to both the operator norm and the $\infty$-norm for all $G \in \trig_{n, 2d}$ with $\|G\|_{\mathcal{F}} \leq 1$\footnote{Using standard estimates, one can get $L = O(n^2d^3) \cdot \|G\|_{\mathcal{F}}$.}. Therefore, if $\theta^* \in G_\star^{\rm loc}$, we get
\[
\lambda_{\min}\bigl(\nabla^2G(\theta)\bigr)
\ge
\lambda_{\min}\bigl(\nabla^2G(\theta^*)\bigr)
-L \|\theta^* - \theta\|_\infty
\ge t-L \cdot\|\theta^* - \theta\|_\infty \geq t/2
\]
for all $\theta \in [0,1]^{n+1}$ with $\|\theta^* - \theta\|_\infty \leq (1/(2L)) \cdot t$. This establishes~\Cref{EQ:conditiontransfer1} with $c=1/(2L)$.

For~\eqref{EQ:conditiontransfer2}, consider the (compact) set
\[
    A \coloneqq \{ \theta \in [0,1]^{n+1} : \dist_\infty(\theta,G_\star^{\rm loc}) \ge (c/2) \cdot t\}.
\]
Let $\widehat{\theta} \in A$ be a global minimizer of $G$ on $A$ (i.e., with $G(\widehat{\theta}) = \min_{\theta \in A} G(\theta)$).
We need to show that ${G(\widehat \theta) - G_{\min} \geq (c^2/16) \cdot t^3}$. Note first that~$\widehat{\theta}$ cannot lie in the interior of $A$ (otherwise $\widehat{\theta}$ would then have to be a local minimizer of $G$ on $[0,1]^{n+1}$, contradicting the definition of $A$). Thus, $\widehat \theta$ lies on the boundary of $A$, meaning there exists a $\theta^* \in G_\star^{\rm loc}$ such that $\|\theta^* - \widehat \theta \|_\infty = (c/2)\cdot t$. Using the lower bound  $\lambda_{\min} (\nabla^2 G(\theta)) \geq t/2$ for $\theta \in [0,1]^{n+1} \setminus A$ in~\Cref{EQ:conditiontransfer1}, Taylor expansion at $\theta^*$  yields
\begin{align*}
    G(\widehat\theta) &= G(\theta^*)
    + \int_0^1 (1-s)\,
        (\widehat\theta-\theta^*)^\top        \nabla^2G\bigl(\theta^*+s(\widehat\theta-\theta^*)\bigr)
        (\widehat\theta-\theta^*)\,ds\\
    &\ge G(\theta^*)
    + \frac{t}{2} \cdot \int_0^1 (1-s)\,
        (\widehat\theta-\theta^*)^\top
        (\widehat\theta-\theta^*)\,ds\\
    &= G(\theta^*)+\frac{t}{4} \cdot \|\widehat\theta-\theta^*\|_2^2
    \geq G_{\min} + \frac{t}{4} \cdot \left(\frac{c}{2}\cdot t\right)^2
    \ge  G_{\min} + \frac{c^2}{16}\cdot t^3. \qedhere
\end{align*}
\end{proof}

\begin{corollary} \label{COR:BRlocal}
    Let $n, d \in \N$. For every $\eta > 1$, there are constants $A, C, c, \mC_0 > 0$ and $k_0 \in \N$, depending on $n, d, \eta$, such that, for every $G \in \trig_{n,2d}$ with $\norm{G}_{\mathcal{F}} =1$ and $0 < \con{G} \leq \mC_0$, we have
\[
\err_k^{\rm trig}(G) \leq C \cdot (\con{G})^{-A} \cdot \exp \left( -c\big( (\con{G})^3 \cdot k\big)^{1/\eta} \right) \quad (\forall k \geq k_0).
\]
\end{corollary}
\begin{proof}
    This follows by combining \Cref{THM:BRmain} (with the modified invariant $\overline{\conBR{G}}$, see the discussion before its definition) and \Cref{PROP:conditioningsimplified}.
\end{proof}
As in \Cref{rem:pedantic}, the condition $0 < \con{G} \leq \mC_0$ can be removed.

\begin{remark} In light of~\Cref{PROP:conditioningsimplified},
    a natural question is whether the original invariant $\conBR{G}$ of Bach-Rudi could be lower bounded in terms of the parameter
    \[
    \conglb{G} := \min_{\theta \in [0,1]^{n+1}} \left\{ \, \lambda_{\min} \left( \nabla^2G(\theta)\right) \colon \theta \text{ is a \emph{global} minimizer of $G$} \, \right\}.
    \]
    It turns out that this is not possible.
    While the first step of the proof of~\Cref{PROP:conditioningsimplified} (establishing~\eqref{EQ:conditiontransfer1}) carries over without problem, the second step (establishing~\Cref{EQ:conditiontransfer2}) does not. In fact, for every $0 < \epsilon \le 1$, the degree-$2$ trigonometric polynomial
    \[
G_\varepsilon(\theta)
=
\frac{1-\cos(4\pi\theta)
+\varepsilon\bigl(1-\cos(2\pi\theta)\bigr)}
{2(1+\varepsilon)}
\]
satisfies $\|G\|_{\mathcal{F}} = 1$ and $\conglb{G_\e} \geq 3\pi^2$, but $\conBR{G_\e} \leq \e$ for all $0 < \epsilon \le 1$.
\end{remark}

\begin{proof}[Proof of~\Cref{THM:BRonSphere}]
    Combine \Cref{LEM:preserveconditioning,LEM:SOStransfer} and \Cref{COR:BRlocal}, applied to $G_F/\norm{G_F}_{\mathcal{F}}$, where $F$ satisfies $\BW{F} =1$.
\end{proof}

\section{Technical proofs}
\label{APP:proofs}
\begin{lemma} \label{LEM:APP_conbound}
Let $F \in \mR_{n, 2d}$. For any local minimizer $\x^*$ of $F$ on $S^n$, we have 
\[
    0\le \lambda_{\min} \big( \Hess F(\x^*) \big) \le 4d^2\BW{F}.
\]
\end{lemma}
\begin{proof}
For every $\bu \in S^n$, it holds that
\[
    |F(\bu)| \le \|F\|_\infty \leq \BW{F},
    \quad    \|\nabla^2F(\bu)\|_{\mathrm{op}}
    \le 2d(2d-1)\BW{F},
\]
see~\cite[{\S}III-1, Prop. 1 and 3]{ShubSmale1993}. Using the definition~\eqref{eq:Hessian} of $\Hess$, we get
\[
\|\Hess F(\bu)\|_{\mathrm{op}}
    \le
\|\nabla^2 F(\bu)\|_{\mathrm{op}}+2d|F(\bu)|
    \le
    4d^2\BW{F}.
\]
At a local minimizer $\x$ of $F$ on $S^n$, the spherical Hessian is positive semidefinite, and so its operator norm is an upper bound on its smallest eigenvalue.
\end{proof}

\begin{proof}[Proof of~\Cref{LEM:preserveconditioning}]
Write
$c_i(\theta)=\cos(2\pi\theta_i)$,  $c(\theta)=(c_0(\theta),\ldots,c_n(\theta))$,
and recall that
\begin{equation} \label{EQ:APP_GF_repeat}
G_F(\theta) \coloneqq P_F(c(\theta)) = F(2c(\theta)) - F_{\min} \cdot \|2c(\theta)\|_2^{2d} + \BW{F} \cdot 2d (\|2c(\theta)\|_2^2 - 1)^2.
\end{equation}
We first wish to bound $\|G_F\|_{\mathcal F}$ in terms of $\BW{F}$.  To do so, we discuss each of the three terms on the right hand side of~\eqref{EQ:APP_GF_repeat} separately.

After expanding $F(\x)=\sum_{|\alpha|=2d} F_\alpha \x^\alpha$, $F_\alpha \in \R$, in the monomial basis, recall that 
\[
   \BW{F}^2=
   \sum_{|\alpha|=2d}
    \frac{F_\alpha^2}{\binom{2d}{\alpha}}.
\]
By Cauchy--Schwarz, and using the multinomial identity $
\sum_{|\alpha|=2d}\binom{2d}{\alpha}
=(n+1)^{2d}$, we get 
\begin{equation} \label{EQ:APP_sumFalpha}    \sum_{|\alpha|=2d}|F_\alpha| = \sum_{|\alpha|=2d} \frac{|F_\alpha|}{\sqrt{{\binom{2d}{\alpha}}}} \cdot \sqrt{\binom{2d}{\alpha}}
    \le
    \sqrt{\sum_{|\alpha|=2d}\frac{F_\alpha^2}{\binom{2d}{\alpha}}}
    \cdot 
    \sqrt{\sum_{|\alpha|=2d}\binom{2d}{\alpha}}    
    =
   \BW{F} \cdot (n+1)^{d}.
\end{equation}
Now, note that, 
\[
F(2c(\theta))
=
\sum_{|\alpha|=2d}F_\alpha
\prod_{i=0}^n(2c_i(\theta))^{\alpha_i}
=
4^d\sum_{|\alpha|=2d}F_\alpha
\prod_{i=0}^n c_i^{\alpha_i}(\theta).
\]
Each $c_i$ satisfies $\|c_i\|_{\mathcal F}=1$. Since the $\mathcal{F}$-norm is submultiplicative, it follows that $\|\prod_{i=0}^n c_i^{\alpha_i}\|_{\mathcal{F}} \leq 1$.
Consequently, using~\Cref{EQ:APP_sumFalpha}, we can bound the $\mathcal{F}$-norm of the first term in the right hand side of~\eqref{EQ:APP_GF_repeat} as
\[
    \|F \circ 2c\|_{\mathcal F}
    \le
    4^d\sum_{|\alpha|=2d}|F_\alpha|
    \le
    4^d(n+1)^d\BW{F}.
\]
For the remaining two terms, write $R(\theta)=\|2c(\theta)\|^2=4\sum_{i=0}^n c_i(\theta)^2.$
Then $\|R\|_{\mathcal F}\le 4(n+1)$. Furthermore,
\[
    R(\theta)-1
    =
    \bigl(2(n+1)-1\bigr)
    +2\sum_{i=0}^n\cos(4\pi\theta_i),
\]
and so
$\|R-1\|_{\mathcal F}=4(n+1)-1$.
Putting things together, we obtain from \eqref{EQ:APP_GF_repeat} that
\begin{align*}
   \|G_F\|_{\mathcal F}
    & = \|F \circ 2c -F_{\min} R^d + 2d \BW{F} (R-1)^2\|_{\mathcal{F}} \\
    &\le
    4^d(n+1)^d\BW{F}
    + |F_{\min}|\,\|R\|_{\mathcal F}^d
    + 2d\BW{F}\|R-1\|_{\mathcal F}^2\\
    &\le
    \bigl(
        2\cdot 4^d(n+1)^d
        +2d(4(n+1)-1)^2
    \bigr)\BW{F}\\
    &\le
    2\bigl(4^d(n+1)^d+16d(n+1)^2\bigr)\BW{F},
\end{align*}
where we have used that $|F_{\min}| \leq \|F\|_\infty \leq \BW{F}$, see~\cite[{\S}III-1, Prop. 1]{ShubSmale1993}.
This proves the first claim of~\Cref{LEM:preserveconditioning}.

For the second part, let $\theta^* \in [0,1]^{n+1}$ be a local minimizer of $G_F$. We wish to bound the smallest eigenvalue $\lambda_{\min}\big( \nabla^2 G_F(\theta^*) \big)$ of the (ordinary) Hessian of $G_F$ at $\theta^*$ in terms of the condition number 
\[
\con{F} = \min_{\x \in S^{n}} \{ \lambda_{\min} \big( \Hess F(\x) \big): \x \text{ is a local minimizer of $F$ on $S^{n}$} \},
\]
where recall $\Hess$ denotes the spherical Hessian~\eqref{eq:Hessian}.
Set
$\x^*=c(\theta^*)$.
Then, $\x^*$ is a local minimizer of $P_F$ 
on the hypercube $[-1,1]^{n+1}$. We first show that $\x^*$ satisfies
\begin{equation} \label{EQ:APP_xnormbound}
\frac{\sqrt{2}}{4}  \leq \|\x^*\|_2 \leq \frac{1}{2}.
\end{equation}
To prove this, first note that, for any $\bu \in S^n$, and $r \geq 0$, we have
\[
    P_F(r\bu)
    =    (2r)^{2d}\bigl(F(\bu)-F_{\min}\bigr)
    +2d\BW{F}(4r^2-1)^2.
\]
The derivative with respect to the radius $r$ is 
\begin{equation} \label{EQ:APP_PF_rderiv}
    \frac{\partial}{\partial r}P_F(r\bu)
    =
    8dr\bigl(
        (2r)^{2d-2}\bigl(F(\bu)-F_{\min}\bigr)
        +4\BW{F}(4r^2-1)
    \bigr).
\end{equation}
For $r > 1/2$, the above computation shows that $\frac{\partial}{\partial r}P_F(r\bu) > 0$. On the other hand, for $r$ sufficiently close to $0$, we have $\frac{\partial}{\partial r}P_F(r\bu) < 0$. Thus, $0$ is not a local minimizer of $P_F$. Consequently, we can write $\x^* = r^* \cdot \bu^*$, where $\bu^* \in S^n$, and $0 < r^* \leq 1/2$. Now, setting~\eqref{EQ:APP_PF_rderiv} to zero
yields
\begin{equation} \label{EQ:APP_radialstation}
    \bigl(F(\bu^*)-F_{\min}\bigr)(2r^*)^{2d-2}
    =
    4\BW{F}\bigl(1-4(r^*)^2\bigr).
\end{equation}
Since $F(\bu^*)-F_{\min} \leq 2 \|F\|_{\infty} \leq 2\BW{F}$ and $r^*\le1/2$, this implies
$\sqrt2/4 \leq r^*$, concluding the proof of~\eqref{EQ:APP_xnormbound}.

Next, we turn to the Hessian $\nabla^2P_F(\x^*)$ of $P_F$ at $\x^*$. We can express this matrix with respect to the orthogonal decomposition
$\R^{n+1}=(\bu^*)^\perp\oplus\R \bu^*$ as follows:
\[
\begin{aligned}
    \nabla^2P_F(\x^*)
    = &
    4(2r^*)^{2d-2}
    \begin{pmatrix}
        \Hess F (\bu^*)+2d\bigl(F(\bu^*)-F_{\min}\bigr) \Id_n
        &
        (2d-1)\spgrad F(\bu^*)
        \\[2mm]
        (2d-1)\bigl(\spgrad F(\bu^*)\bigr)^\top
        &
        2d(2d-1)\bigl(F(\bu^*)-F_{\min}\bigr)
    \end{pmatrix}
    \\[2mm]
    &\quad+
    32d\BW{F}
    \begin{pmatrix}
        \bigl(4(r^*)^2-1\bigr)\Id_n & 0\\[2mm]
        0 & 12(r^*)^2-1
    \end{pmatrix}.
\end{aligned}
\]
Above, the spherical gradient $\spgrad$ and Hessian $\Hess$ are
expressed in an orthonormal basis of $(\bu^*)^\perp$.

Note that $\bu^*$ must be a local minimizer of $F$ on $S^n$, which implies $\spgrad F(\bu^*)=0$. Therefore, the off-diagonal blocks vanish. Moreover, using~\Cref{EQ:APP_radialstation} the diagonal blocks simplify to
\begin{equation} \label{EQ:APP_HESS_PF}
    \nabla^2P_F(\x^*)
    =
    \begin{pmatrix}
        4(2r^*)^{2d-2}\Hess F(\bu^*) & 0\\[2mm]
        0 &
        64d\BW{F}
        \bigl(4(r^*)^2+(d-1)(1-4(r^*)^2)\bigr)
    \end{pmatrix}.
\end{equation}
By definition, $\lambda_{\min}(\Hess F(\bu^*)) \geq \con{F}$. Since $r^* \ge \sqrt{2}/4$ by~\eqref{EQ:APP_xnormbound}, we thus have
\[
    4(2r^*)^{2d-2}\Hess F(\bu^*)
    \succeq
    2^{3-d} \con{F} \cdot \Id_n.
\]
The bottom-right entry of~\Cref{EQ:APP_HESS_PF} represents another eigenvalue of $\nabla^2P_F(\x^*)$, and it is lower bounded by $32d\BW{F}$. In principle, this would be a good enough bound, but for clarity of the final result we remark that, using~\Cref{LEM:APP_conbound},
\[
    2^{3-d} \con{F}
    \le
    2^{5-d}d^2\BW{F}
    \le
    32d\BW{F}.
\]
It follows that
\[
    \nabla^2P_F(\x^*)\succeq 2^{3-d} \con{F} \cdot \Id_{n+1}.
\]
Finally, we need to transfer this result to $G_F = P_F \circ c$. (Recall that $c(\theta) = (\cos2\pi\theta_0,\ldots,
        \cos2\pi\theta_n)$.)
Writing
\[
    D_\theta
    =
    \operatorname{diag}
    \bigl(
        \sin(2\pi\theta_0),\ldots,
        \sin(2\pi\theta_n)
    \bigr),
\] 
and using the fact that $\nabla P_F(\x^*)=0$, the chain rule gives
\[
    \nabla^2G_F({\theta^*})
    =
    (2\pi)^2
    D_{\theta^*}\nabla^2P_F(\x^*)D_{\theta^*}.
\]
Recalling that $(x_i^*)^2 = \cos 2\pi \theta^*_i = 1 - (\sin 2\pi\theta^*_i)^2$ for each $i$, and that $\|\x^*\|_2 \le 1/2$ by~\eqref{EQ:APP_xnormbound}, we find that
\[
    D_{\theta^*}^2
    =
    \operatorname{diag}
    \bigl(1-(x_0^*)^2,\ldots,1-(x_n^*)^2\bigr)
    \succeq \frac34 \cdot \Id_{n+1}.
\]
Therefore,
\[
    \nabla^2G_F(\theta^*)
    \succeq
    (2\pi)^2\cdot\frac34\cdot 2^{3-d} \con{F} \cdot \Id_{n+1}
    =
    \frac{24\pi^2}{2^d}\,\con{F} \cdot \Id_{n+1},
\]
as required.
\end{proof}

\begin{proof}[Proof of~\Cref{COR:superpoly3}]
Let $F \in \mR_{n,2d}$ be such that $\BW{F}=1$.
Write $t=\con{F}>0$, and fix $\eta=2$. \Cref{THM:BRonSphere} shows, for some
$A,C,c>0$ and $k_0\in\N$, depending only on $n,d$, that
\[
    \err_k(F)
    \le C t^{-A}\exp\left(-c(t^3k)^{1/2}\right)
    \quad (\forall k\ge k_0).
\]
This implies that, for every fixed $K>0$, there is a constant~$C_K>0$,
depending only on $n,d,K$, such that
\begin{equation} \label{EQ:Appendix:conditioned}
    \err_k(F)\le C_K t^{-A}(t^3k)^{-K}
    \quad (\forall k\ge k_0).
\end{equation}
This is almost the required statement, except for the factor $t^{-A}$. Recall from \Cref{THM:worstcase} that we have the uniform bound
\[
    \err_k(F)\le C_0k^{-2}
    \quad (\forall k\ge k_0),
\]
where $C_0$ depends only on $n, d$, and we have potentially chosen a bigger $k_0$, still depending only on~${n, d}$.

Fix $M>0$.
If $t\ge1$, taking $K=M$ in~\eqref{EQ:Appendix:conditioned}
immediately gives ${\err_k(F)\le C_M(t^3k)^{-M}}$.
Thus we may assume that $0<t<1$.
If $M\le2$, the uniform bound already suffices. Assume then $M > 2$, and choose
\[
    K= M + \frac{A(M-2)}{6}.
\]
For every $k\ge k_0$, there are now two options:

\begin{enumerate}
    \item If $k\le t^{-3M/(M-2)}$, then $k^{M-2}\le t^{-3M}$,
so the uniform bound gives
\[
    \err_k(F)\le C_0k^{-2}
    \le C_0t^{-3M}k^{-M}
    =C_0(t^3k)^{-M}.
\]
\item If $k>t^{-3M/(M-2)}$, then
$t^3k>t^{-6/(M-2)}$, and $t^{-A}\le (t^3k)^{A(M-2)/6}=(t^3k)^{K-M}$.
Then, inequality~\eqref{EQ:Appendix:conditioned} gives
\[
    \err_k(F)
    \le C_Kt^{-A}(t^3k)^{-K}
    \le C_K(t^3k)^{-M}.
\]
\end{enumerate}
Thus, in both cases, choosing $C_M = \max \{ C_0, C_K \}$, which only depends on $n, d, M$, we have
\[
    \err_k(F)
    \le \frac{C_M}{t^{3M} \cdot k^M}
    \qquad (\forall k\ge k_0). \qedhere
\]
\end{proof}

\bibliography{references}
\end{document}